\documentclass[preprint,12pt,review,authoryear]{elsarticle}
\usepackage{hyperref}
\usepackage{amsmath}
\usepackage{amsfonts}
\usepackage{amssymb}
\usepackage{graphicx}
\usepackage{algorithm}
\usepackage{algorithmic}
\usepackage{enumitem}  
\usepackage{amsmath}   
\usepackage{booktabs}  
\usepackage{multirow}  
\usepackage{float}
\usepackage{soul}
\sethlcolor{yellow}
\usepackage{booktabs,multirow,tabularx,makecell,xcolor,threeparttable}
\usepackage{pifont}
\newcommand{\cmark}{\ding{51}}
\newcommand{\xmark}{\ding{55}}
\usepackage{siunitx}
\usepackage[table]{xcolor}
\usepackage{newtxtext,newtxmath}
\usepackage{algorithm,algorithmic}
\definecolor{rowblue}{cmyk}{0.05, 0.00, 0.00, 0.00}
\newcommand{\src}[1]{\scriptsize\textcolor{black!65}{#1}}

\graphicspath{{./figs}{./photos}}
\newcommand{\RmNum}[1]{\uppercase\expandafter{\romannumeral#1}}

\newcommand{\fang}[1]{#1}

\date{}  
\begin{document}
\begin{frontmatter}

\title{CMRC: Consistent Multi-level Representation Calibration for Cross-Domain Zero-Shot Anomaly Detection}
\author[wzu]{Hangxu Fang}

\author[szu,nottingham]{Gui Wang}

\author[xidian]{Jinjian Wu}

\author[wzu]{Liyan An}

\author[wzu,nasdaq]{Wanglong Lu\corref{cor1}}
\ead{lwlxhl@gmail.com}

\author[wzu]{Hanli Zhao\corref{cor1}}
\ead{hanlizhao@wzu.edu.cn}

\cortext[cor1]{Corresponding authors.}

\affiliation[wzu]{
    organization={College of Computer Science and Artificial Intelligence, Wenzhou University},
    city={Wenzhou},
    country={China}
}

\affiliation[szu]{
    organization={College of Computer Science and Software Engineering, Shenzhen University},
    city={Shenzhen},
    country={China}
}

\affiliation[nottingham]{
    organization={School of Computer Science, University of Nottingham},
    city={Nottingham},
    country={United Kingdom}
}

\affiliation[xidian]{
    organization={School of Artificial Intelligence, Xidian University},
    city={Xi'an},
    country={China}
}

\affiliation[nasdaq]{
    organization={AI/Analytics team at Nasdaq},
    city={St. John's},
    country={Canada}
}
\begin{abstract}
Zero-shot anomaly detection requires detecting anomalies in unseen target domains using only source-domain training data. While vision-language models provide a strong foundation, existing methods do not sufficiently address the systematic scale drift of decision signals across the pixel, image, and semantic levels under domain shift, which makes source-derived thresholds less reliable even when threshold-free metrics remain strong. \fang{To improve the effectiveness of transferring source-domain
thresholds to unseen
target domains, we propose
Consistent Multi-Level Representation Calibration (CMRC)
to enhance the cross-domain stability of
multi-level representations.} At the pixel level, a spectral representation calibrator suppresses frequency noise from domain shift by treating the patch token spectrum as a calibration target rather than a discriminative cue. At the image level, a dual-tier prototype reference memory provides a transferable normal reference \fang{using a shared global
prototype bank and per-class residual banks.} At the semantic level, a semantic retrieval prompt calibrator adapts class-conditioned prompts through learned offsets and retrieval-based interpolation for unseen categories. Experiments on 15 industrial and medical benchmarks
demonstrate strong cross-domain detection performance
and improved transferability of source-derived
decision thresholds without target-domain recalibration.

\end{abstract}
\end{frontmatter}
\section{Introduction}
\label{sec:intro}

The rapid development of intelligent manufacturing and medical imaging has fueled the demand for automated inspection, making zero-shot anomaly detection (ZSAD) an essential research area in computer vision~\citep{li2025clipsam,xiang2026uniad}. Under real-world deployment, anomaly detectors are often applied to new factories, devices, or acquisition settings, which makes cross-domain ZSAD a challenging task~\citep{xiang2026uniad}.

Many vision-language models (VLMs), such as CLIP~\citep{radford2021clip}, provide a strong foundation for anomaly inspection without target-domain training data. In order to provide robust detection, many existing methods make use of prompt engineering or adaptation strategies to align visual and text modalities~\citep{xiang2026uniad,li2025clipsam}. The support of strict source-only deployment is also important in a variety of industrial applications, where collecting target-domain anomaly labels and recalibrating decision thresholds is highly impractical, as anomalies are intrinsically rare and costly to annotate.

\begin{figure*}[t]
    \centering
    \includegraphics[width=0.95\linewidth]{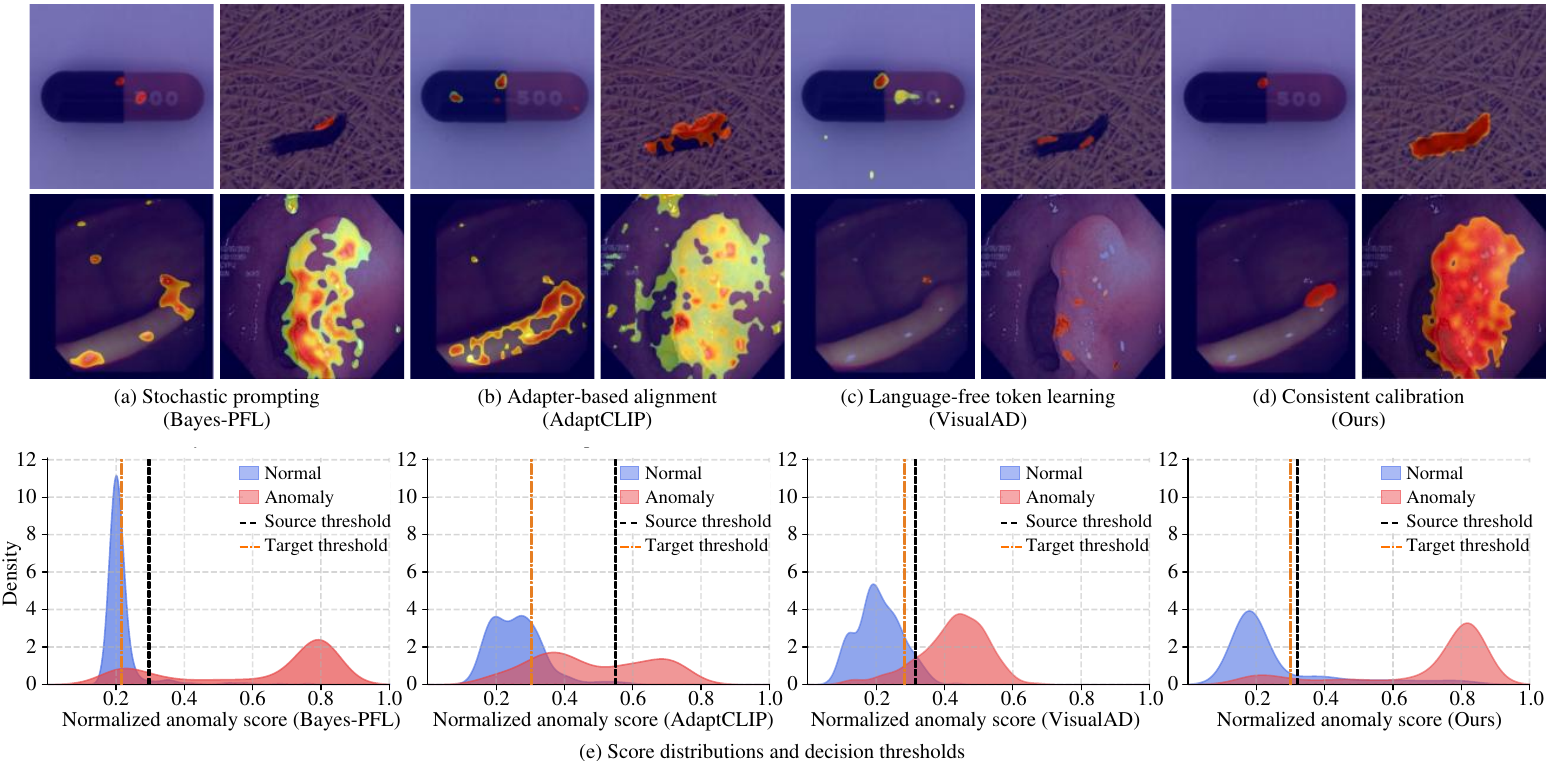}
    \caption{{Cross-domain comparison of anomaly localization and
    decision-threshold transfer. (a)-(d) show qualitative anomaly
    localization results of Bayes-PFL, AdaptCLIP, VisualAD, and
    CMRC (ours), respectively, on representative industrial and
    medical samples. (e) shows the corresponding normalized
    anomaly-score distributions on DTD-Synthetic. The black dashed
    line marks the Untuned-F1 threshold selected on the source domain
    VisA, while the orange dash-dotted line marks the threshold that
    maximizes F1 on the target domain. Existing methods exhibit
    larger gaps between the two thresholds, whereas CMRC maintains
    closer alignment, \fang{motivating the stabilization of cross-domain anomaly scores.}}}
    \label{fig:figure1}
\end{figure*}

There are some limitations in existing VLM-based anomaly detection methods. The first limitation is the difficulty in maintaining the comparability of discriminative signals under domain shift. Existing techniques~\citep{jeong2023winclip,zhou2024anomalyclip,qu2025bayespfl} primarily improve prompt expressiveness  {or
visual-text alignment, while the cross-domain comparability of the resulting
anomaly scores is not explicitly constrained. Therefore, improved discrimination
does not necessarily preserve a source-derived decision threshold on unseen
target domains.} As shown in Fig.~\ref{fig:figure1}(e), while state-of-the-art (SOTA) methods may perform high-quality detection, they are likely to include severe scale shift in their fused anomaly scores, causing the thresholds that maximize F1 on the source and target domains to drift apart. The second problem is the instability of multi-level anomaly evidence. When transferring to new domains, pixel-level anomaly responses often become over-activated on domain-specific textures, image-level scores lose a stable normal reference, and semantic-level visual-text similarity scales vary unpredictably. 

With this in mind, we explored ways to tackle these limitations. We investigated whether incorporating a multi-level calibration mechanism can stabilize cross-domain decision signals. By stabilizing these heterogeneous signals under distribution shift, we {aim to keep} source-derived operating rules reliable on unseen targets. {To reduce dependence on target-domain recalibration, we investigated whether explicitly calibrating representations at the pixel, image, and semantic levels could help reduce threshold drift.} Instead of pursuing more complex prompt designs, we examined whether frequency-domain gating, prototype reference memory, and semantic retrieval priors could achieve consistent representation calibration.

We thus introduce a \textbf{C}onsistent \textbf{M}ulti-level \textbf{R}epresentation \textbf{C}alibration framework (\textbf{CMRC}) for cross-domain ZSAD to address these challenges. First, since pixel-level responses suffer from spectral distribution shift, we design our framework by introducing a \textbf{S}pectral \textbf{R}epresentation \textbf{C}alibrator (\textbf{SRC}) that stabilizes responses via multi-scale frequency-domain gating and lightweight sequence modeling. Second, for the seamless integration of image-level references, we design a \textbf{D}ual-\textbf{T}ier \textbf{P}rototype \textbf{R}eference \textbf{M}emory (\textbf{DPRM}). \fang{It provides a transferable reference using a global prototype
bank shared across source classes and a residual bank for
each source class.} Moreover, {
to address category-dependent semantic variation
}, we present a \textbf{S}emantic \textbf{R}etrieval \textbf{P}rompt \textbf{C}alibrator (\textbf{SRPC}) that calibrates class-conditioned prompt tokens before text encoding and uses retrieval-based fallback for unseen classes. \fang{Our CMRC stabilizes pixel-, image-,
and semantic-level representations and decision scores
to improve the transferability of source-derived
decision thresholds without target-domain recalibration. Here, calibration refers to representation and
decision-score stabilization, rather than probabilistic
calibration.} {Extensive comparisons on 15 benchmarks show that CMRC improves both cross-domain detection performance and threshold stability over prior methods, as demonstrated in Fig.~\ref{fig:figure1}.}

In summary, our paper makes the following contributions:
\begin{itemize}[leftmargin=*, itemsep=3pt]
    \item A consistent multi-level representation calibration framework for cross-domain zero-shot anomaly detection, which shifts the focus from prompt expressiveness to cross-domain representation calibration.
    \item A spectral representation calibrator that stabilizes pixel-level anomaly responses under frequency drift through multi-scale frequency-domain gating.
    \item A dual-tier prototype reference memory \fang{with a shared
global bank and per-class residual banks for image-level
reference construction.}
    \item A semantic retrieval prompt calibrator that {adapts class-conditioned prompts through learned and retrieval-based offsets.}
    \item Extensive experiments demonstrating that CMRC improves fixed-threshold detection performance across domains, outperforming prior VLM-based methods without target-domain recalibration.
\end{itemize}

\section{Related work}

\subsection{Zero-shot anomaly detection} 
\label{sec:rel_zero}

Zero-shot anomaly detection (ZSAD) requires a model trained on auxiliary source-domain data to detect anomalous samples in unseen target categories, without using any target-domain training data~\citep{xiang2026uniad,li2025clipsam}. 
The advent of CLIP~\citep{radford2021clip} established the dominant paradigm for image recognition~\citep{liu2024probpruning} and ZSAD.
Within this paradigm, WinCLIP~\citep{jeong2023winclip} demonstrated the potential of CLIP-based models by ensembling hand-crafted prompt templates. To improve adaptability, AnomalyCLIP~\citep{zhou2024anomalyclip} and AdaCLIP~\citep{cao2024adaclip} introduced learnable prompt optimization, while AdaptCLIP~\citep{gao2026adaptclip} incorporated lightweight adapter networks. TokenCLIP~\citep{zhou2025tokenclip} pushed alignment granularity to the token level. PromptMoE~\citep{shao2025promptmoe} and Bayes-PFL~\citep{qu2025bayespfl} improved prompt generalization via mixture-of-experts and Bayesian sampling.

{
Although these methods improve prompt expressiveness, visual-text
alignment, or feature adaptation, their primary objective is
discrimination rather than score stability under domain shift.
Regarding calibration, \citet{wang2025miscalibration} show that
prompt tuning can cause confidence miscalibration and introduce
dynamic outlier regularization to constrain the drift of 
text embeddings for unseen classes. \citet{zhang2026fgr} address calibration under
distribution shift without target-domain access, combining
low-pass filtering of training images with gradient rectification
to protect in-distribution calibration. These studies connect
calibration to semantic representation stability and frequency
robustness, respectively. However, they focus on the agreement
between predicted confidence and accuracy, whereas CMRC adjusts
multi-level representations to improve the transferability of
source-selected anomaly thresholds.
}

Other works explore alternative anomaly modeling strategies~\citep{wang2026dlr}.  {For example, frequency-separated normalizing flow has been used for industrial
anomaly detection and localization~\citep{hua2026fjflow}.} \fang{UnDBot~\citep{peng2024undbot} detects social bots
in an unsupervised manner based on structural
information theory.}
VisualAD~\citep{hou2026visualad} and AnomalyVFM~\citep{fucka2026anomalyvfm} build anomaly detectors directly on foundation visual features, discarding language cues. {FE-CLIP~\citep{gong2025feclip} exploits frequency-domain cues to improve zero-shot anomaly detection and cross-domain generalization.} {
These methods improve anomaly modeling from different perspectives, but do not
explicitly consider whether the resulting decision scores remain comparable
across domains. CMRC addresses this issue through multi-level representation
calibration, aiming to preserve the effectiveness of source-derived thresholds
on unseen target domains.
}

\subsection{Few-shot anomaly detection}
\label{sec:rel_fewshot}

Few-shot anomaly detection relaxes the source-only constraint by assuming a small number of normal target-domain reference samples are available~\citep{zhao2026proclip}. For instance, DictAS~\citep{qu2025dictas} formulates few-shot anomaly segmentation as a dictionary lookup problem, while ProtoAD~\citep{huang2024protoad} leverages prototype learning to model normality. UniVAD~\citep{gu2025univad} further studies a training-free unified few-shot paradigm using only a few normal target samples during testing. While limited target-domain support can significantly stabilize representation learning and anomaly localization, these methods operate under a fundamentally different assumption from strict source-only deployment.

By contrast, our setting {excludes} any target-domain data or few-shot supervision during both training and calibration. Therefore, we {focus on} stabilizing multi-level decision signals under distribution shift, with the goal of {improving the reliability with which} source-derived decision thresholds {transfer to} unseen targets.

\begin{figure*}[t]
    \centering
    \includegraphics[width=0.97\linewidth]{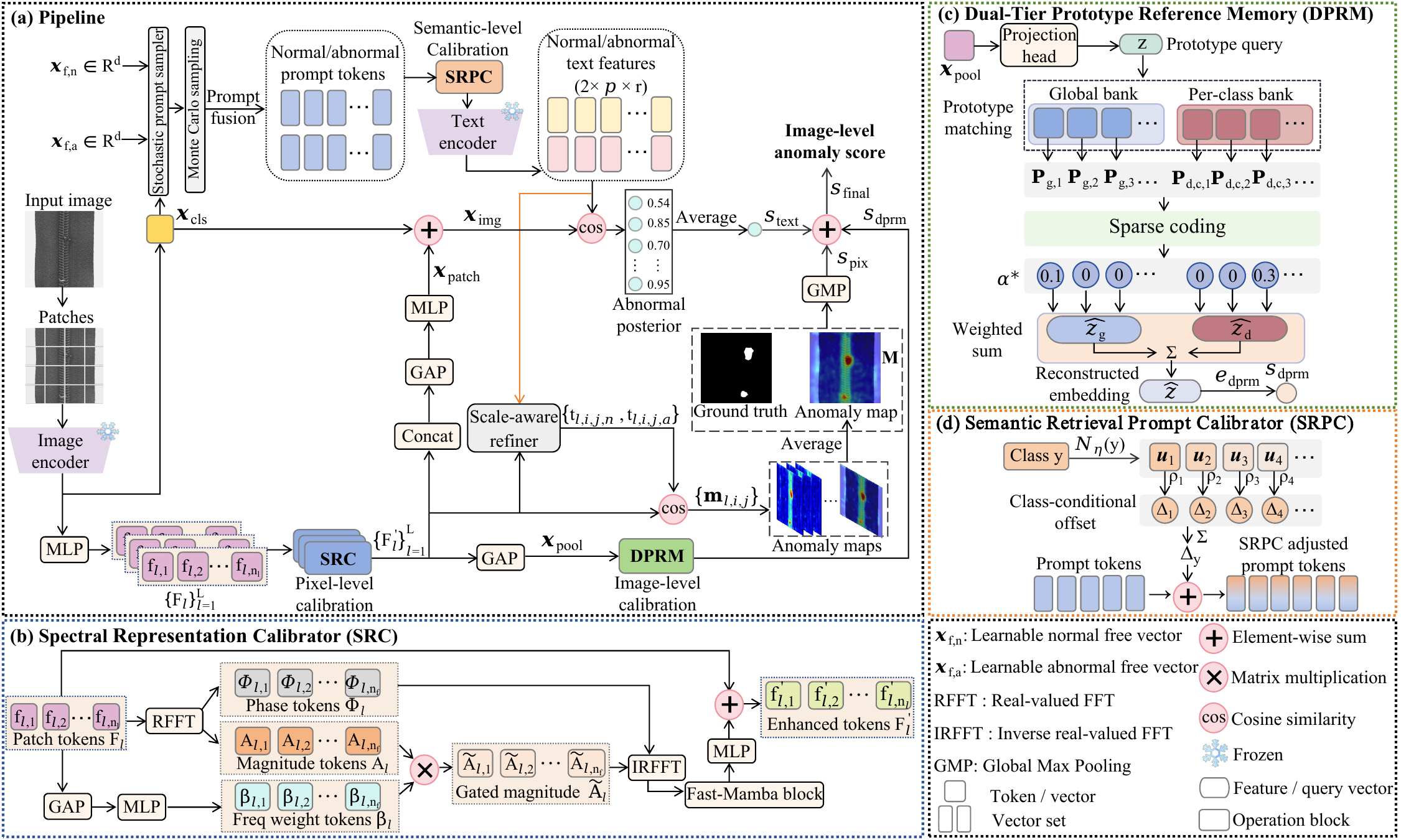}
    \caption{Overall framework of CMRC. Built on a VLM backbone, CMRC introduces three coordinated calibration branches: SRC stabilizes pixel-level patch token representations via spectral recalibration; DPRM provides a prototype-based normal reference {to produce the image-level prototype anomaly score $s_{\mathrm{dprm}}$}; and SRPC aligns class-conditioned text embeddings across categories for consistent semantic matching. {The three branches jointly produce a pixel-level anomaly map $\mathbf{M}$, a text-matching anomaly score $s_{\mathrm{text}}$, and a prototype score $s_{\mathrm{dprm}}$, which are fused into the image-level anomaly score $s_{\mathrm{final}}$.}}
    \label{fig:placeholder1}
\end{figure*}



\section{Method}

{As illustrated in Fig.~\ref{fig:placeholder1}(a), CMRC mitigates cross-domain score drift at the pixel, image, and semantic levels through dedicated calibrators. Given an input image, a frozen CLIP encoder~\citep{radford2021clip} produces a global class token  $\boldsymbol{x}_{\mathrm{cls}}\in\mathbb{R}^{d}$ and multi-scale patch tokens $\{\mathbf{F}_{l}\}_{l=1}^{L}$, where $\mathbf{F}_{l}\in\mathbb{R}^{n_{l}\times d}$. The Spectral Representation Calibrator (SRC, Fig.~\ref{fig:placeholder1}(b)) recalibrates the frequency spectrum of each $\mathbf{F}_{l}$ to suppress domain-specific noise, yielding stabilized tokens $\{\mathbf{F}'_{l}\}$, where $\mathbf{F}'_{l}\in\mathbb{R}^{n_{l}\times d}$. These are pooled into $\boldsymbol{x}_{\mathrm{pool}}\in\mathbb{R}^{d}$ and routed to the Dual-Tier Prototype Reference Memory (DPRM, Fig.~\ref{fig:placeholder1}(c)) to produce $s_{\mathrm{dprm}}$; in parallel, these tokens $\{\mathbf{F}'_{l}\}$ are projected via a lightweight MLP into $\boldsymbol{x}_{\mathrm{patch}}\in\mathbb{R}^{d}$ and summed with $\boldsymbol{x}_{\mathrm{cls}}\in\mathbb{R}^{d}$ to form the image representation $\boldsymbol{x}_{\mathrm{img}}=\boldsymbol{x}_{\mathrm{cls}}+\boldsymbol{x}_{\mathrm{patch}}$. On the text side, a stochastic prompt sampler generates $p$ templates with $r$ Monte-Carlo samples each; the Semantic Retrieval Prompt Calibrator (SRPC, Fig.~\ref{fig:placeholder1}(d)) injects a class-conditional offset $\boldsymbol{\Delta}_c\in\mathbb{R}^{t\times d}$ before encoding, and a scale-aware text refiner aligns the encoded embeddings with local visual tokens $\mathbf{F}'_{l}$ at each scale. Two-class matching then yields an anomaly map $\mathbf{M}\in\mathbb{R}^{h\times w}$ and a text score $s_{\mathrm{text}}$; the final score $s_{\mathrm{final}}$ fuses $s_{\mathrm{text}}$, $s_{\mathrm{dprm}}$, and a pixel statistic $s_{\mathrm{pix}}$ from $\mathbf{M}$ (Sec.~\ref{sec:anom_map_score}).} 

\subsection{Spectral representation calibrator}
\label{sec:src}

%

As discussed, pixel-level anomaly responses are highly sensitive to spectral distribution shifts. The Spectral Representation Calibrator (SRC) addresses this by treating the spectrum of patch tokens as a calibration target. A 1D real-valued FFT along the token dimension exposes the energy distribution, which SRC recalibrates before mapping the result back to the token space through gated residual fusion. 

At each scale $l$, SRC operates on $\mathbf{F}_{l}\in\mathbb{R}^{n_{l}\times d}$ independently and outputs $\mathbf{F}'_{l}\in\mathbb{R}^{n_{l}\times d}$. Let $n_{l,\mathrm{f}}=\lfloor n_{l}/2\rfloor+1$ denote the number of positive-frequency components. We first apply a real-valued FFT~\citep{chi2020fastfourier} to $\mathbf{F}_{l}$ along the token dimension and decompose the spectrum into magnitude and phase:
\begin{equation}
\begin{aligned}
\mathbf{F}_{l,\mathrm{fft}}
&=
\operatorname{RFFT}(\mathbf{F}_{l})
\in \mathbb{C}^{n_{l,\mathrm{f}}\times d},\\
\mathbf{A}_l
&= \left|\mathbf{F}_{l,\mathrm{fft}}\right| + \epsilon_1,\qquad
\boldsymbol{\Phi}_l
 = \arg\!\left(\mathbf{F}_{l,\mathrm{fft}}\right),
\end{aligned}
\label{eq:src_fft}
\end{equation}
where {\(\operatorname{RFFT}(\cdot)\) denotes the real-valued FFT operator
applied along the token dimension}, $\arg(\cdot)$ extracts the phase of a complex-valued input, and $\epsilon_1$ is a small constant for numerical stability. {$\mathbf{A}_l \in \mathbb{R}^{n_{l,\mathrm{f}} \times d}$ and $\boldsymbol{\Phi}_l \in \mathbb{R}^{n_{l,\mathrm{f}} \times d}$ denote the magnitude and phase matrices, respectively.} Since modifying the phase would alter the relative ordering and positional structure of tokens, SRC recalibrates only the magnitude while keeping the phase fixed.


{SRC calibrates the magnitude spectrum via a channel-averaged frequency gate and then refines the reconstructed tokens with a lightweight sequence model:}
\begin{equation}
\begin{aligned}
\boldsymbol{\beta}_l
=
\operatorname{G}_{\mathrm{fre}}\!\left(
\operatorname{mean}(\mathbf{A}_l)
\right),\qquad
\widetilde{\mathbf{A}}_l = \mathbf{A}_l \odot \boldsymbol{\beta}_l,\\
\widetilde{\mathbf{F}}_l
=
\operatorname{IRFFT}
\!\left(
\widetilde{\mathbf{A}}_l \odot e^{i\boldsymbol{\Phi}_l}
\right),\qquad
\mathbf{Y}_l
=
\operatorname{H}(\widetilde{\mathbf{F}}_l),
\end{aligned}
\label{eq:src_calib}
\end{equation}
{where \(\operatorname{mean}(\cdot)\) denotes channel-wise averaging; \(\boldsymbol{\beta}_l\in\mathbb{R}^{n_{l,\mathrm{f}}}\)  is the predicted frequency gate, broadcast along the channel dimension before the element-wise product to give the gated magnitude \(\widetilde{\mathbf{A}}_l\in\mathbb{R}^{n_{l,\mathrm{f}}\times d}\); \(\operatorname{IRFFT}(\cdot)\) is the inverse RFFT; and \(\widetilde{\mathbf{F}}_l,\mathbf{Y}_l\in\mathbb{R}^{n_{l}\times d}\) are the inverse-FFT output and the sequence-refined tokens, respectively. {\(\operatorname{G}_{\mathrm{fre}}(\cdot)\) is a
two-layer MLP (Linear-GELU-Linear-Sigmoid), independently instantiated
at each feature scale without parameter sharing, and
\(\operatorname{H}(\cdot)\) is a lightweight sequence model for
capturing long-range spatial dependencies among the calibrated tokens.}}


We instantiate \(\operatorname{H}(\cdot)\) as a stack of two Fast-Mamba blocks. Specifically designed to improve parallelism over the standard Mamba~\citep{gu2024mamba}, Fast-Mamba retains the gated projection and depth-wise 1D convolution but replaces the sequential-scan state update with a parallel prefix sum along the token dimension. Furthermore, unlike FourierMamba~\citep{li2025fouriermamba}, which applies state-space scanning directly over Fourier feature maps to model inter-frequency correlations, our \(\operatorname{H}(\cdot)\) strictly acts on the token sequence after it has been returned to the spatial domain (via inverse FFT) to capture spatial dependencies among the frequency-calibrated tokens.


{Finally, to prevent the calibrated token activations from drifting too far from the original CLIP feature space and thereby breaking visual-text alignment, we inject the calibrated signal through a gated residual connection rather than replacing the original tokens outright:}
\begin{equation}
\mathbf{F}'_{l}
=
\operatorname{LN}\!\left(
(1-\zeta)\mathbf{F}_{l}
+
\zeta\bigl(\mathbf{Y}_l \odot
\operatorname{G}_{\mathrm{res}}(\mathbf{Y}_l)\bigr)
\right),
\label{eq:src_fuse}
\end{equation}
{{where \(\operatorname{G}_{\mathrm{res}}(\cdot)\) is a {two-layer MLP (Linear-ReLU-Linear-Sigmoid)}, applied channel-wise to produce an element-wise gate in $(0,1)^{n_l\times d}$; } {\(\zeta\in(0,1)\) is the sigmoid of a learnable scalar, and}
\(\operatorname{LN}(\cdot)\) denotes LayerNorm.} {The calibrated tokens $\{\mathbf{F}'_{l}\}_{l=1}^{L}$ are subsequently used both {to compute $s_{\mathrm{dprm}}$} through DPRM and for pixel-level matching with the calibrated text features from SRPC.}
\subsection{Dual-tier prototype reference memory}
\label{sec:prm}

{While SRC stabilizes pixel-level evidence}, reliable computation of the image-level anomaly score requires a stable normal reference. Under cross-domain deployment, target-domain samples and labels are {assumed to be withheld}, and direct feature-space matching can be disrupted by distribution shifts across domains. DPRM addresses this by maintaining a compact prototype memory, learned on the source domain, \fang{with two tiers: a global tier
$\mathbf{P}_{\mathrm{g}}$ shared across source classes and a
domain-residual tier $\mathbf{P}_{\mathrm{d},c}$ maintained
for each source class. At test time on unseen target classes,
only the global tier is used, allowing DPRM to provide a
transferable reference without requiring target-domain data.}


Given the pooled feature $\boldsymbol{x}_{\mathrm{pool}}\in\mathbb{R}^{d}$,
DPRM first projects it into a normalized prototype-space embedding $\boldsymbol{z}\in\mathbb{R}^{d_{\mathrm p}}$:
\begin{equation}
\boldsymbol{z}
=
\frac{\operatorname{P}(\boldsymbol{x}_{\mathrm{pool}})}
{\left\|\operatorname{P}(\boldsymbol{x}_{\mathrm{pool}})\right\|_2}
\in\mathbb{R}^{d_{\mathrm p}},
\label{eq:prm_proj}
\end{equation}
{where \(\operatorname{P}(\cdot)\) is a lightweight projection head implemented as a two-layer MLP with hidden dimension $1024$ and output dimension $d_{\mathrm p}=256$, followed by $\ell_2$ normalization, and $\|\cdot\|_2$ denotes the $\ell_2$-norm.} DPRM maintains a global
prototype bank $\mathbf{P}_{\mathrm{g}}\in\mathbb{R}^{k_{\mathrm{g}}\times d_{\mathrm p}}$
shared across all classes, where $k_{\mathrm{g}}$ denotes the number of global
prototypes, and per-class prototype banks
$\mathbf{P}_{\mathrm{d},c}\in\mathbb{R}^{k_{\mathrm{d}}\times d_{\mathrm p}}$ for source
training classes $c\in\mathcal{C}_{\mathrm{train}}$, where $k_{\mathrm{d}}$
denotes the number of domain-residual prototypes for each class. {For a seen class $c$, the full prototype set is the row-wise $\ell_2$-normalized concatenation $\mathbf{P}_c=[\mathbf{P}_{\mathrm{g}};\mathbf{P}_{\mathrm{d},c}]\in\mathbb{R}^{k\times d_{\mathrm p}}$, where $k=k_{\mathrm{g}}+k_{\mathrm{d}}$; at test time on unseen target classes, only the global bank $\mathbf{P}_{\mathrm{g}}$ is used.}

To obtain a compact reconstruction, we solve for the non-negative sparse
coefficients $\boldsymbol{\alpha}^{*}$ via the constrained sparse coding
problem:

\begin{equation}
\boldsymbol{\alpha}^{*}
=
\arg\min_{\boldsymbol{\alpha}}
\frac{1}{2}
\left\|
\boldsymbol{z}-\mathbf{P}_c^{\top}\boldsymbol{\alpha}
\right\|_2^2
+
\lambda_{\mathrm s}\|\boldsymbol{\alpha}\|_1,
\quad
\text{s.t. }
\boldsymbol{\alpha}\ge \mathbf{0},\;
\mathbf{1}^{\top}\boldsymbol{\alpha}\le\tau_{\mathrm{sp}},
\label{eq:prm_sparse}
\end{equation}

{where {$\|\cdot\|_1$ denotes the $\ell_1$-norm,} $\lambda_{\mathrm s}>0$ controls sparsity, \(\tau_{\mathrm{sp}}>0\) bounds the total
activation mass, and $\mathbf{1}\in\mathbb{R}^{k}$ denotes the all-ones
vector, so that $\mathbf{1}^{\top}\boldsymbol{\alpha}
=\sum_{j=1}^{k}\alpha_j$ constrains the total coefficient budget. }{We approximately solve Eq.~\eqref{eq:prm_sparse} using a projected
proximal-gradient procedure that alternates gradient updates,
soft-thresholding, and projection onto the non-negative
coefficient-budget constraint. }{Since \(\mathbf{P}_c\) concatenates the global and per-class banks, the
reconstructed embedding {\(\widehat{\boldsymbol{z}}=\mathbf{P}_c^{\top}\boldsymbol{\alpha}^{*}\)} can be decomposed into
a global-bank contribution \(\widehat{\boldsymbol{z}}_{\mathrm{g}}\) and a
per-class-bank contribution \(\widehat{\boldsymbol{z}}_{\mathrm{d}}\).}

DPRM combines reconstruction error and prototype activation sparsity to
define the anomaly energy $e_{\mathrm{dprm}}$:
\begin{equation}
e_{\mathrm{dprm}}
=
\mu\,
\|\boldsymbol{z}-\widehat{\boldsymbol{z}}\|_2^2
+
(1-\mu)\,
\frac{1}{k}
\sum_{j=1}^{k}
\mathbb{I}\!\left\{\alpha_j^{*}>\epsilon_2\right\},
\label{eq:prm_energy}
\end{equation}
where {\(\mu\in[0,1]\)} balances reconstruction fidelity and sparse prototype usage, $\epsilon_2$ is a small activation threshold, and {{\(\mathbb{I}\{\cdot\}\)} denotes the indicator function,
which equals \(1\) when its condition is true and \(0\) otherwise. The reconstructed embedding is defined as
$\widehat{\boldsymbol{z}}=\mathbf{P}_c^{\top}\boldsymbol{\alpha}^{*}$.} The first term measures how well the pooled feature can be
explained by the prototype reference, while the second term penalizes
diffuse prototype activation. To obtain a score in $[0,1]$, we map the
energy through a shifted sigmoid:
\begin{equation}
s_{\mathrm{dprm}}
=
\operatorname{sigmoid}
\!\left(
\gamma\,(e_{\mathrm{dprm}}-\delta_{\mathrm{dprm}})
\right),
\label{eq:prm_score}
\end{equation}
where $\delta_{\mathrm{dprm}}$ is an exponential moving average of the DPRM energy $e_{\mathrm{dprm}}$ over source-domain normal samples (decay $0.99$), computed during training and frozen at inference, and $\gamma$ is a user-specified scaling factor controlling transition sharpness. The output $s_{\mathrm{dprm}}\in(0,1)$ serves as the image-level prototype anomaly score that is later integrated with the text-matching and pixel-level scores in Section~\ref{sec:anom_map_score} for image-level anomaly detection.

\subsection{Semantic retrieval prompt calibrator}
\label{sec:SRPC}


{Existing prompt methods improve expressiveness through learnable contexts or stochastic sampling, but share prompt parameters across categories, leaving the text-visual similarity scale inconsistent under cross-domain deployment. SRPC addresses this gap with a class-conditional offset $\boldsymbol{\Delta}_c$ injected into the prompt tokens before text encoding: for seen classes it is learned directly from training; for unseen classes it is estimated by retrieving {the nearest source
neighbors using CLIP text embeddings,
weighted by retrieval confidence $\alpha_y$.}}

{Formally, SRPC operates on top of Prompt Flow~\citep{qu2025bayespfl} as the stochastic sampler. {It conditions the sampler on the same global class token $\boldsymbol{x}_{\mathrm{cls}}$ and two learnable free vectors $\boldsymbol{x}_{\mathrm{f},\mathrm{n}},\boldsymbol{x}_{\mathrm{f},\mathrm{a}}\in\mathbb{R}^{d}$, and maintains a base prompt bank $\mathbf{U}_{\mathrm{base},{\sigma}}\in\mathbb{R}^{p\times t\times d}$ with ${\sigma}\in\{\mathrm{n},\mathrm{a}\}$ for the normal and abnormal variants.} Let $\mathcal{C}_{\mathrm{train}}$ denote the source training classes; SRPC further maintains a global offset $\boldsymbol{\Delta}_{\mathrm{g}}\in\mathbb{R}^{t\times d}$ and a class-specific offset table $\mathbf{W}_{\Delta}\in\mathbb{R}^{|\mathcal{C}_{\mathrm{train}}|\times(td)}$, both zero-initialized.}
For a seen source class $c\in\mathcal{C}_{\mathrm{train}}$, the
class-conditional offset $\boldsymbol{\Delta}_c$ is:
\begin{equation}
\boldsymbol{\Delta}_c = \boldsymbol{\Delta}_{\mathrm{g}} + \operatorname{reshape}_{t\times d}(\mathbf{W}_{\Delta}[c]) \in \mathbb{R}^{t\times d},
\label{eq:srpc_seen}
\end{equation}
where \(\operatorname{reshape}_{t\times d}(\cdot)\) reshapes a vector into a $t\times d$ matrix.

{For an unseen target class \(y \notin \mathcal{C}_{\mathrm{train}}\), {we retrieve its nearest source neighbors using CLIP text embeddings~\citep{zhang2024teg}.} Specifically, {let $\mathcal{N}_{\eta}(y)$
denote the set of the $\eta$ nearest source classes to $y$ under these
embeddings, where $\eta$ is the number of retrieved neighbors.} Let \(\boldsymbol{u}_y\in\mathbb{R}^d\) and \(\boldsymbol{u}_i\in\mathbb{R}^d\) denote the \(\ell_2\)-normalized CLIP text embeddings of the target class \(y\) and the source class indexed by \(i\), respectively. {For each neighbor \(i \in \mathcal{N}_{\eta}(y)\), the retrieval weight 
\(\rho_i \in (0,1)\) and the resulting class-conditional offset 
\(\boldsymbol{\Delta}_y\) are computed as:}}
\begin{equation}
\begin{gathered}
\rho_i =
\frac{
\exp\!\left(\tau_{\mathrm{sem}}\boldsymbol{u}_i^{\top}\boldsymbol{u}_y\right)
}{
\sum_{j\in\mathcal{N}_{\eta}(y)}
\exp\!\left(\tau_{\mathrm{sem}}\boldsymbol{u}_j^{\top}\boldsymbol{u}_y\right)
},
\quad i\in\mathcal{N}_{\eta}(y),\\[6pt]
\alpha_y =
1+\frac{1}{\log \eta}
\sum_{i\in\mathcal{N}_{\eta}(y)}
\rho_i\log \rho_i,\\[6pt]
\boldsymbol{\Delta}_y
=
\boldsymbol{\Delta}_{\mathrm{g}}
+
\alpha_y
\sum_{i \in \mathcal{N}_{\eta}(y)}
\rho_i\,\operatorname{reshape}_{t\times d}(\mathbf{W}_{\Delta}[i]),
\end{gathered}
\label{eq:srpc_unseen}
\end{equation}
{where \(\exp(\cdot)\) denotes the exponential function,  {$\tau_{\mathrm{sem}}$ is a user-specified retrieval {scaling factor} controlling {transition sharpness}, {$\rho_i$ is the retrieval weight of neighbor $i$, and $\alpha_y\in[0,1]$ measures how concentrated the retrieval distribution is. A high $\alpha_y$ indicates that the retrieval
weights are concentrated on a small subset of
neighbors, so their offsets are interpolated with higher confidence; a low $\alpha_{y}$ causes the estimate to fall back toward the global offset $\boldsymbol{\Delta}_{\mathrm{g}}$.}}

{To adapt the injection strength across categories, we introduce a difficulty-aware gain. {The difficulty score $\xi_c$ is a coarse per-class modulation. At each
mini-batch, the image-level loss is logged for every class present in it, and we compute $\xi_c$ as:}
\begin{equation}
z_c=\frac{\chi_c-\chi_g}{v_g},
\qquad
\xi_c=\operatorname{sigmoid}(z_c),
\end{equation}
{where $\chi_c$ is the mean loss over class $c$'s loss window, $\chi_g$ and
$v_g$ are the mean and standard deviation over the global loss window pooled
over all classes. }

For an unseen target class \(y\), which has no training history of its own, we transfer the difficulty score from its retrieved source neighbors by setting \(\xi_y = \sum_{i\in\mathcal{N}_{\eta}(y)} \rho_i\xi_i\), where \(\xi_i\) denotes the difficulty score of the source class indexed by \(i\).}
{Let \(\boldsymbol{\Delta}\) and \(\xi\) denote the offset and difficulty score of the current class. We define the calibrated prompt tokens \(\widetilde{\mathbf{U}}_{\mathrm{base},\sigma}\in\mathbb{R}^{p\times t\times d}\) as:
}
{
\begin{equation}
{\widetilde{\mathbf{U}}_{\mathrm{base},\sigma} = \mathbf{U}_{\mathrm{base},\sigma} + (1+\xi)\bigl(\boldsymbol{\Delta}\odot\operatorname{G}_{\mathrm{dif}}(\xi)\bigr),\quad {\sigma}\in\{\mathrm{n},\mathrm{a}\},}
\label{eq:srpc_inject}
\end{equation}}
{where  the scalar factor \((1+\xi)\in(1,2)\) amplifies the injected offset for harder classes, \(\operatorname{G}_{\mathrm{dif}}(\cdot)\) is a {two-layer MLP (Linear-ReLU-Linear-Sigmoid)}  that maps the scalar difficulty score \(\xi\) to a channel-wise gate in \((0,1)^{d}\). {The gate is conditioned only on $\xi$; class specificity is carried
by the class-conditional offset $\boldsymbol{\Delta}$.}  \(\boldsymbol{\Delta}\odot\operatorname{G}_{\mathrm{dif}}(\xi)\in\mathbb{R}^{t\times d}\) is broadcast across the \(p\) templates of \(\mathbf{U}_{\mathrm{base},\sigma}\). For a seen source class, \((\boldsymbol{\Delta},\xi)=(\boldsymbol{\Delta}_c,\xi_c)\); for an unseen target class, \((\boldsymbol{\Delta},\xi)=(\boldsymbol{\Delta}_y,\xi_y)\).} The calibrated prompt
tokens $\widetilde{\mathbf{U}}_{\mathrm{base},\sigma}$ are fed into the frozen
CLIP text encoder to produce class-conditioned normal/abnormal text
 features for improved semantic discrimination across categories. {These text features, together with the calibrated visual tokens $\{\mathbf{F}'_{l}\}_{l=1}^{L}$ from SRC, are then matched as described in Section~\ref{sec:anom_map_score} to produce the pixel-level anomaly map and the text-based image-level score.}
\subsection{Anomaly map and anomaly score}
\label{sec:anom_map_score}

With the calibrated visual tokens $\{\mathbf{F}'_{l}\}_{l=1}^{L}$ from SRC, the image-level prototype anomaly score $s_{\mathrm{dprm}}$ from DPRM, and the calibrated text features from SRPC in place, we now describe how the final pixel-level anomaly map and image-level anomaly score are produced.


{Anomaly map and image-level score are produced under a two-class normal/abnormal matching scheme. We adopt Residual Context Alignment (RCA)~\citep{qu2025bayespfl} as our scale-aware text refiner. At each scale $l$, RCA refines the normal/abnormal text embeddings using the calibrated visual tokens $\mathbf{F}'_{l}$, producing two scale-specific text vectors per (template, sample), $\boldsymbol{t}_{l,i,j,\mathrm{n}}\in\mathbb{R}^{d}$ and $\boldsymbol{t}_{l,i,j,\mathrm{a}}\in\mathbb{R}^{d}$, where the subscripts $\mathrm{n}$ and $\mathrm{a}$ index the normal and abnormal classes, $i\in\{1,\dots,p\}$ indexes templates, and $j\in\{1,\dots,r\}$ indexes Monte-Carlo samples. For each patch location, {we first $\ell_2$-normalize the calibrated visual token and the two refined text vectors, compute their normalized dot-product similarities as two-class logits}, apply a two-class softmax, and take the abnormal probability as the patch-level response $\boldsymbol{m}_{l,i,j}\in\mathbb{R}^{n_{l}}$.}


The final anomaly map $\mathbf{M}\in\mathbb{R}^{h\times w}$ is obtained by aggregating responses across all scales, templates, and samples:
\begin{equation}
\mathbf{M}=\frac{1}{Lpr}\sum_{l=1}^{L}\sum_{i=1}^{p}\sum_{j=1}^{r}\operatorname{U}\!\left( \operatorname{reshape}_{h_{l}\times w_{l}}(\boldsymbol{m}_{l,i,j}) \right)\in\mathbb{R}^{h\times w},
\label{eq:map_agg_compact}
\end{equation}
where \(\operatorname{reshape}_{h_{l}\times w_{l}}(\cdot)\) reshapes a
length-\(n_{l}\) vector into an \(h_{l}\times w_{l}\) map and
\(\operatorname{U}(\cdot)\) denotes bilinear upsampling to the input
resolution.


For image-level classification, we use the global visual representation $\boldsymbol{x}_{\mathrm{img}}$, and compute the text-matching anomaly score $s_{\mathrm{text}}\in(0,1)$ by averaging the abnormal posterior over all prompt instances:
\begin{equation}
s_{\mathrm{text}}
=
\frac{1}{pr}
\sum_{i=1}^{p}
\sum_{j=1}^{r}
\left[
\operatorname{softmax}
\!\left(
[q_{i,j,\mathrm{n}},\,q_{i,j,\mathrm{a}}]
\right)
\right]_{2}
\in(0,1),
\label{eq:text_score_compact}
\end{equation}
{where $q_{i,j,\mathrm{n}}=\boldsymbol{x}^{\top}_{\mathrm{img}}\boldsymbol{t}_{L,i,j,\mathrm{n}}$ and $q_{i,j,\mathrm{a}}=\boldsymbol{x}^{\top}_{\mathrm{img}}\boldsymbol{t}_{L,i,j,\mathrm{a}}$ are the normal and abnormal logits {using the text vectors from the last scale}, and $[\cdot]_2$ extracts the second entry (the abnormal-class probability) of the two-class softmax output.}

{To incorporate a localized cue, we derive a pixel-level statistic $s_{\mathrm{pix}}\in(0,1)$ from the anomaly map $\mathbf{M}$ as the peak abnormal probability over all spatial locations, \(s_{\mathrm{pix}} = \operatorname{GMP}(\mathbf{M})\), where \(\operatorname{GMP}(\cdot)\) denotes global max pooling. {Since SRC is designed to suppress unstable local over-activation, this peak is less likely to be dominated by spurious high-frequency responses, serving as a localized complement to $s_{\mathrm{text}}$ and $s_{\mathrm{dprm}}$.} The final fused anomaly score $s_{\mathrm{final}}$ is then computed as:}
\begin{equation}
s_{\mathrm{final}}
=
\omega_{1}s_{\mathrm{text}}
+
\omega_{2}s_{\mathrm{dprm}}
+
\omega_{3}s_{\mathrm{pix}},
\qquad
\omega_{1}+\omega_{2}+\omega_{3}=1,
\label{eq:final_score_compact}
\end{equation}
where $(\omega_1, \omega_2, \omega_3)$ are {non-negative user-specified fusion weights}, and $s_{\mathrm{final}}\in(0,1)$ is the final fused image-level anomaly score. 

\subsection{Loss functions}
\label{sec:loss}


{The three branches are optimized with their respective objectives. The text-matching branch $s_{\mathrm{text}}$ is supervised by
the classification loss $\mathcal{L}_{\mathrm{cls}}$, the pixel-level
branch (the anomaly map $\mathbf{M}$, from which $s_{\mathrm{pix}}$ is
obtained) by the segmentation loss $\mathcal{L}_{\mathrm{seg}}$, and the
prototype branch $s_{\mathrm{dprm}}$ by the DPRM term
$\mathcal{L}_{\mathrm{dprm}}$ within $\mathcal{L}_{\mathrm{reg}}$. The
fused score $s_{\mathrm{final}}$ is computed with user-specified weights only at
inference.} The total objective is:
\begin{equation}
\mathcal{L}_{\mathrm{total}}
=
\mathcal{L}_{\mathrm{cls}}
+
\mathcal{L}_{\mathrm{seg}}
+
\mathcal{L}_{\mathrm{reg}},
\label{eq:loss_stage1_compact}
\end{equation}
where $\mathcal{L}_{\mathrm{cls}}$ is the binary cross-entropy loss between the text-matching anomaly score $s_{\mathrm{text}}$ and the image-level normal/abnormal label, and $\mathcal{L}_{\mathrm{seg}}$ {uniformly} sums Focal~\citep{lin2017focalloss} and Dice~\citep{milletari2016vnet} losses computed on each per-scale upsampled response map prior to their aggregation into $\mathbf{M}$ in Eq.~\eqref{eq:map_agg_compact}. 
{Thus $\mathcal{L}_{\mathrm{seg}}$ optimizes the {detection of the} anomaly map $\mathbf{M}$ for anomaly localization.} \fang{Both normal and anomalous images in the source-domain
training split are used for $\mathcal{L}_{\mathrm{cls}}$
with image-level labels, while $\mathcal{L}_{\mathrm{seg}}$
is supervised by the corresponding pixel-level masks.
Only $\mathcal{L}_{\mathrm{dprm}}$ uses source-normal
samples exclusively.}

The regularization term \(\mathcal{L}_{\mathrm{reg}}\) collects auxiliary
objectives that stabilize the prompt distribution, diversify prompt
templates, maintain a compact prototype reference space, and improve
image-level feature separation:
\begin{equation}
\mathcal{L}_{\mathrm{reg}}
=
\lambda_{\mathrm{pf}}\mathcal{L}_{\mathrm{pf}}
+
\lambda_{\mathrm{ort}}\mathcal{L}_{\mathrm{ort}}
+
\lambda_{\mathrm{dprm}}\mathcal{L}_{\mathrm{dprm}}
+
\lambda_{\mathrm{rep}}\mathcal{L}_{\mathrm{rep}},
\label{eq:loss_reg_compact}
\end{equation}
where $\lambda_{\mathrm{pf}}$, $\lambda_{\mathrm{ort}}$, $\lambda_{\mathrm{dprm}}$, and $\lambda_{\mathrm{rep}}$ are non-negative loss weights, set to $\lambda_{\mathrm{pf}}=0.01$ and $\lambda_{\mathrm{ort}}=\lambda_{\mathrm{dprm}}=\lambda_{\mathrm{rep}}=0.1$ in all experiments. 
%
{$\mathcal{L}_{\mathrm{pf}}$ and $\mathcal{L}_{\mathrm{ort}}$~\citep{qu2025bayespfl} constrain the sampled prompt distribution and encourage diversity among the $p$ prompt templates, respectively.}

The DPRM objective $\mathcal{L}_{\mathrm{dprm}}$ stabilizes the prototype reference space using source-domain normal samples:
\begin{equation}
\mathcal{L}_{\mathrm{dprm}}
=
\|\boldsymbol{z}-\widehat{\boldsymbol{z}}\|_2^2
+
\mathcal{R}_{\mathrm{orth}}(\mathbf{P}_{\mathrm{g}})
+
\frac{1}{|\mathcal{C}_{\mathrm{train}}|}
\sum_{c\in\mathcal{C}_{\mathrm{train}}}
\mathcal{R}_{\mathrm{orth}}(\mathbf{P}_{\mathrm{d},c}),
\label{eq:loss_dprm}
\end{equation}
where the first term is the sparse reconstruction error {with $\widehat{\boldsymbol{z}}=\mathbf{P}_c^{\top}\boldsymbol{\alpha}^{*}$ from Eq.~\eqref{eq:prm_sparse}.} For a prototype bank \(\mathbf{P}\) (\(\mathbf{P}_{\mathrm{g}}\) or \(\mathbf{P}_{\mathrm{d},c}\)) with \(\ell_2\)-normalized rows, \(\mathcal{R}_{\mathrm{orth}}(\mathbf{P})\)
{is computed from the 
off-diagonal entries of the Gram matrix \(\mathbf{P}\mathbf{P}^{\top}\) 
and penalizes large pairwise similarities between different prototypes 
in the same bank, encouraging non-redundant prototype representations.} {
The prototype banks are optimized through the DPRM
objective on source-domain normal samples and are
additionally updated online using an exponential moving
average of source-normal features.
}

The auxiliary repulsion term $\mathcal{L}_{\mathrm{rep}}$~\citep{cao2024eyeblink} is activated only when the mini-batch contains both normal and anomalous samples. For each (normal, anomalous) pair, it applies a hinge penalty $\max\!\bigl(0,\,\cos(\cdot,\cdot)+m_{\mathrm{rep}}\bigr)$ on the cosine similarity between their image-level features, with a user-specified margin $m_{\mathrm{rep}}=0.5$, and averages this penalty over all such pairs in the mini-batch. 


\section{Experiment}
\subsection{Settings}
\label{sec:exp_settings}
\textbf{Implementation.}
We introduce SRC, DPRM, and SRPC as calibration components on top of a
frozen CLIP backbone, while keeping the remaining pipeline settings
unchanged.
All experiments are conducted on a single NVIDIA RTX 4090 GPU, and the reported results are averaged over 5 random seeds.

We use CLIP ViT-L/14@336px~\citep{radford2021clip} as the backbone and freeze both the image and text encoders in all experiments.
The input resolution is fixed at $518{\times}518$.
For pixel-level localization, we extract patch features from layers $\{6,12,18,24\}$ of the 24-layer image encoder.
We set the number of prompt templates to $p{=}3$,  
{with a learnable 
context length and state length~\citep{qu2025bayespfl} of 5 each, and 
draw $r=1$ Monte-Carlo sample per template during training and $r=10$ 
at inference.}
We optimize learnable parameters with Adam using an initial learning rate of $1{\times}10^{-4}$ and a batch size of 8.

{For SRC, we use $\epsilon_1=10^{-6}$ for FFT numerical stability. {
The Fast-Mamba refinement contains two blocks at each feature scale, with
a feature dimension of 1024, a state dimension of 8, and an expansion factor
of 1.5, giving an inner dimension of 1536. The depth-wise 1D convolution uses
a kernel size of 3 with padding 1. The Fast-Mamba parameters are independently
instantiated for the four feature scales without parameter sharing.
}For DPRM, we use $k_{\mathrm{g}}=3$ global prototypes and $k_{\mathrm{d}}=2$ domain-residual prototypes per class, with sparse-coding hyperparameters $\lambda_{\mathrm{s}}=0.1$ and $\tau_{\mathrm{sp}}=1.0$, energy trade-off $\mu=0.7$, activation threshold $\epsilon_2=10^{-3}$, and {scaling factor} $\gamma=10$. {The sparse-coding solver for Eq.~\eqref{eq:prm_sparse} uses a fixed step size of $0.01$ and
at most 15 iterations. Starting from the fifth iteration,
it terminates early when the $\ell_2$ norm of the coefficient
change falls below $10^{-4}$.}  
{For SRPC, we set the number of retrieved source classes to $\eta=5$ and use $\tau_{\mathrm{sem}}=10.0$; the source set contains $|\mathcal{C}_{\mathrm{train}}|=12$ classes for VisA and $|\mathcal{C}_{\mathrm{train}}|=15$ classes for MVTec-AD.} {For the difficulty score, $\chi_c$ uses the 30 most recent losses of class $c$, while $\chi_g$ and $v_g$ use the 200 most recent losses pooled over all source classes.} {These are sliding windows
updated after each mini-batch by appending the newly observed
losses. Their lengths remain fixed, while their contents evolve
during training, allowing $\xi_c$ to be recomputed from the
updated loss statistics.} {When the loss history is insufficient, we use the default difficulty
prior $\xi_c=0.5$.}
 For the anomaly score, we use {user-specified weights} $(\omega_1,\omega_2,\omega_3)=(0.8,0.1,0.1)$.
}

{We adopt a two-stage training schedule~\citep{qu2025bayespfl}.
In Stage~\RmNum{1}, we jointly optimize the calibration
modules (SRC, DPRM, and SRPC), the prompts, and the
image-level branch to learn calibrated multi-level
representations. In Stage~\RmNum{2}, the calibration
modules and prompts are frozen, while only the
image-level branch is further optimized to sharpen
image-level feature separation.
The two-stage training process uses a maximum budget
of 20 epochs in total. Stage~\RmNum{1} begins at the
first epoch and transitions to Stage~\RmNum{2} when
the validation pixel-level AP does not improve for
three consecutive epochs. Stage~\RmNum{2} stops when
the validation image-level AP does not improve for
three consecutive epochs.}
{Stage transition and early stopping use the held-out
source validation split covering all source categories.
The checkpoint with the best source-validation metric
is retained in each stage. The implementation will be made publicly available upon publication.}

\textbf{Datasets.}
We evaluate on 15 real-world datasets spanning industrial inspection and medical imaging.
The industrial domain includes 7 benchmarks:
MVTec-AD~\citep{bergmann2019mvtec},
VisA~\citep{visa2022},
BTAD~\citep{btad2021},
KSDD2~\citep{ksdd2020},
RSDD~\citep{rsdd2018},
DAGM~\citep{dagm2007}, and
DTD-Synthetic~\citep{dtd2014}.
The medical domain includes 8 benchmarks:
HeadCT~\citep{headct2018},
BrainMRI~\citep{brainmri2015},
Br35H~\citep{br35h2020},
ISIC~\citep{isic2018},
CVC-ColonDB~\citep{cvc_colondb2015},
CVC-ClinicDB~\citep{cvc_clinicdb2015},
Endo~\citep{endo2017}, and
Kvasir~\citep{kvasir2017}. {ISIC, CVC-ColonDB, CVC-ClinicDB, Endo, and Kvasir are evaluated
at the pixel level because their evaluation sets contain only
lesion-bearing images with segmentation masks. HeadCT, BrainMRI,
and Br35H are evaluated at the image level because they contain
both normal and anomalous images but lack pixel-level annotations.}

Following previous cross-domain ZSAD practice~\citep{qu2025bayespfl}, we train on VisA and directly evaluate on all remaining industrial and medical datasets without accessing target-domain training data.  {We choose VisA as the default source, noting that it shares
only one directly overlapping category with MVTec-AD
(capsules/capsule). }\fang{The corresponding objects differ visually.
Each category is included in the average of its
respective target dataset; neither is merged nor
excluded. The Mean row in Table~\ref{tab:industrial}
is the unweighted average of all seven dataset rows,
including the reverse MVTec-AD$\rightarrow$VisA setting.} We also report the reverse setting of training on MVTec-AD and evaluating on VisA. {For threshold selection, we stratify the labeled source samples by category and anomaly label, using 80\% for training and reserving 20\% as a disjoint validation split.} \fang{Target-domain images and annotations are used only
for evaluation. Training, validation, model selection,
and operating-threshold selection for Untuned-F1 use
source-domain data only. F1max is computed
retrospectively by sweeping thresholds on each
target evaluation set for reporting.}

\textbf{Metrics.}
We report AUROC, AP, and F1max for image-level classification and
pixel-level localization.  F1max follows the standard evaluation protocol in CLIP-based ZSAD~\citep{jeong2023winclip} and is computed as the maximum F1 score over all decision thresholds on the evaluation domain. To further evaluate threshold transferability in deployment, we report Untuned-F1, which applies the thresholds that maximize F1 selected on the {source validation split} directly to the target domain
image-level scores or pixel-level anomaly maps, with thresholds
selected separately at each level, without target-domain recalibration~\citep{perini2022trade}.
This metric reflects whether a source-selected operating point remains
effective after direct transfer to an unseen target domain. Image-level Untuned-F1 is not reported for datasets without normal
samples, where fixed-threshold image-level deployment evaluation is
not well-defined.

{Further implementation details and additional analyses
of temperature-scaling baselines, SRPC retrieval and sensitivity,
computational complexity, and cross-domain threshold differences
are provided in the supplementary document.}

\subsection{Comparison with SOTA methods}
\label{sec:sota_comp}
We compare with representative zero-shot anomaly detection methods spanning diverse paradigms:
WinCLIP (CVPR 2023)~\citep{jeong2023winclip},
APRIL-GAN (arXiv 2023)~\citep{chen2023aprilgan},
CLIP-AD (arXiv 2023)~\citep{chen2023clipad},
AnomalyCLIP (ICLR 2024)~\citep{zhou2024anomalyclip},
AdaCLIP (ECCV 2024)~\citep{cao2024adaclip},
Bayes-PFL (CVPR 2025)~\citep{qu2025bayespfl},
AdaptCLIP (AAAI 2026)~\citep{gao2026adaptclip},
and VisualAD (CVPR 2026)~\citep{hou2026visualad}.
 All compared methods are reproduced from their publicly available open-source implementations and are evaluated under the same dataset splits, preprocessing, and metric protocol for fair comparison.
 
\begin{table*}[t]
    \centering
    \caption{{{Performance on industrial anomaly detection benchmarks (\%). We compare CMRC with representative zero-shot anomaly detection methods, including WinCLIP~\citep{jeong2023winclip}, APRIL-GAN~\citep{chen2023aprilgan}, CLIP-AD~\citep{chen2023clipad}, AnomalyCLIP~\citep{zhou2024anomalyclip}, AdaCLIP~\citep{cao2024adaclip}, Bayes-PFL~\citep{qu2025bayespfl}, AdaptCLIP~\citep{gao2026adaptclip}, and VisualAD~\citep{hou2026visualad}. \fang{The VisA row reports the reverse MVTec-AD$\rightarrow$VisA setting. The Mean row is the unweighted average of all seven
dataset rows, including the reverse-transfer setting.} Image-level and pixel-level AUROC and AP (mean$\pm$std), where higher is better. Best results are in red and second best results in blue.}}}
    \label{tab:industrial}
    \begingroup
    \footnotesize
    \newcommand{\cmrcstd}[1]{{\scriptsize$\pm$#1}}
    \renewcommand{\arraystretch}{1.18}
    \setlength{\tabcolsep}{3.3pt}
    \resizebox{\textwidth}{!}{
    \begin{tabular}{lccccccccc}
        \toprule

        \multirow{2}{*}{Dataset} & {WinCLIP} & {APRIL-GAN} & {CLIP-AD} & AnomalyCLIP & AdaCLIP & Bayes-PFL & AdaptCLIP & VisualAD & CMRC \\

        & \src{CVPR 2023} & \src{arXiv 2023} & \src{arXiv 2023} & \src{ICLR 2024} & \src{ECCV 2024} & \src{CVPR 2025} & \src{AAAI 2026} & \src{CVPR 2026} & \multicolumn{1}{c}{\src{Ours}} \\
        \midrule

        \multicolumn{10}{c}{Image-level (AUROC$\uparrow$ (\%), AP$\uparrow$ (\%))} \\
        \midrule

        MVTec-AD
        & 90.4\cmrcstd{0.6}, 95.6\cmrcstd{0.8}
        & 86.2\cmrcstd{0.9}, 93.6\cmrcstd{0.8}
        & 91.4\cmrcstd{0.5}, 96.3\cmrcstd{0.6}
        & 91.3\cmrcstd{0.6}, 96.1\cmrcstd{0.7}
        & \textcolor{blue}{92.5\cmrcstd{0.4}}, \textcolor{blue}{96.7\cmrcstd{0.6}}
        & 91.6\cmrcstd{0.4}, 95.7\cmrcstd{0.6}
        & 92.4\cmrcstd{0.5}, 96.1\cmrcstd{0.6}
        & 91.9\cmrcstd{0.5}, 96.6\cmrcstd{0.6}
        & \textcolor{red}{93.1\cmrcstd{0.4}, 96.9\cmrcstd{0.5}} \\

        VisA
        & 75.5\cmrcstd{1.1}, 78.7\cmrcstd{1.2}
        & 77.6\cmrcstd{1.0}, 80.9\cmrcstd{1.2}
        & 77.8\cmrcstd{0.9}, 81.3\cmrcstd{1.0}
        & 71.4\cmrcstd{1.2}, 76.9\cmrcstd{1.3}
        & \textcolor{blue}{86.6\cmrcstd{0.7}}, \textcolor{blue}{89.3\cmrcstd{0.8}}
        & 86.3\cmrcstd{0.8}, 88.5\cmrcstd{0.9}
        & 85.0\cmrcstd{0.8}, 87.7\cmrcstd{0.9}
        & 84.7\cmrcstd{0.7}, 87.6\cmrcstd{0.9}
        & \textcolor{red}{87.7\cmrcstd{0.7}, 89.9\cmrcstd{0.8}} \\

        BTAD
        & 83.3\cmrcstd{0.9}, 84.1\cmrcstd{1.0}
        & 74.2\cmrcstd{1.1}, 71.5\cmrcstd{1.2}
        & 82.3\cmrcstd{0.9}, 87.7\cmrcstd{0.9}
        & 87.7\cmrcstd{0.8}, 90.5\cmrcstd{0.8}
        & 92.1\cmrcstd{0.6}, 92.0\cmrcstd{0.7}
        & \textcolor{blue}{94.8\cmrcstd{0.5}}, 95.6\cmrcstd{0.6}
        & 94.5\cmrcstd{0.4}, 94.1\cmrcstd{0.7}
        & \textcolor{red}{94.9\cmrcstd{0.5}}, \textcolor{blue}{97.0\cmrcstd{0.6}}
        & \textcolor{red}{94.9\cmrcstd{0.4}, 98.4\cmrcstd{0.7}} \\

        KSDD2
        & 93.5\cmrcstd{0.5}, 77.9\cmrcstd{0.8}
        & 90.5\cmrcstd{0.8}, 92.1\cmrcstd{0.7}
        & 97.9\cmrcstd{0.3}, 98.2\cmrcstd{0.4}
        & 91.3\cmrcstd{0.7}, 93.1\cmrcstd{0.7}
        & 97.0\cmrcstd{0.4}, 97.8\cmrcstd{0.5}
        & 97.7\cmrcstd{0.5}, 98.0\cmrcstd{0.5}
        & 96.1\cmrcstd{0.4}, 96.7\cmrcstd{0.6}
        & \textcolor{blue}{98.0\cmrcstd{0.3}}, \textcolor{blue}{98.3\cmrcstd{0.4}}
        & \textcolor{red}{98.1\cmrcstd{0.3}, 98.4\cmrcstd{0.5}} \\

        RSDD
        & 85.3\cmrcstd{1.0}, 65.3\cmrcstd{1.4}
        & 88.7\cmrcstd{0.8}, 90.6\cmrcstd{0.9}
        & 96.2\cmrcstd{0.4}, 96.8\cmrcstd{0.5}
        & 89.1\cmrcstd{0.8}, 90.8\cmrcstd{0.9}
        & 97.5\cmrcstd{0.3}, 98.0\cmrcstd{0.4}
        & 97.0\cmrcstd{0.5}, 97.8\cmrcstd{0.7}
        & 97.7\cmrcstd{0.3}, 98.0\cmrcstd{0.4}
        & \textcolor{red}{98.5\cmrcstd{0.3}, 98.6\cmrcstd{0.4}}
        & \textcolor{blue}{98.3\cmrcstd{0.4}, 98.4\cmrcstd{0.4}} \\

        DAGM
        & 89.6\cmrcstd{0.8}, 90.4\cmrcstd{0.9}
        & 89.8\cmrcstd{0.8}, 93.5\cmrcstd{0.8}
        & 88.1\cmrcstd{0.9}, 93.1\cmrcstd{0.8}
        & 95.3\cmrcstd{0.5}, 96.8\cmrcstd{0.5}
        & 96.7\cmrcstd{0.4}, 98.0\cmrcstd{0.4}
        & 97.5\cmrcstd{0.3}, 98.3\cmrcstd{0.5}
        & 95.1\cmrcstd{0.5}, 96.4\cmrcstd{0.6}
        & \textcolor{blue}{98.0\cmrcstd{0.3}, 98.4\cmrcstd{0.4}}
        & \textcolor{red}{98.1\cmrcstd{0.4}, 98.6\cmrcstd{0.4}} \\

        DTD-Synthetic
        & 95.4\cmrcstd{0.4}, 97.8\cmrcstd{0.5}
        & 83.9\cmrcstd{1.0}, 93.6\cmrcstd{0.9}
        & 95.6\cmrcstd{0.4}, 98.5\cmrcstd{0.4}
        & 93.6\cmrcstd{0.5}, 97.3\cmrcstd{0.5}
        & 95.6\cmrcstd{0.4}, 98.3\cmrcstd{0.4}
        & \textcolor{blue}{97.3\cmrcstd{0.4}}, \textcolor{blue}{99.0\cmrcstd{0.4}}
        & 93.6\cmrcstd{0.5}, 96.8\cmrcstd{0.5}
        & 96.9\cmrcstd{0.3}, \textcolor{blue}{99.0\cmrcstd{0.3}}
        & \textcolor{red}{98.3\cmrcstd{0.2}, 99.4\cmrcstd{0.3}} \\

        \rowcolor{rowblue}
        Mean
        & 87.6, 84.3
        & 84.4, 88.0
        & 89.9, 93.1
        & 88.5, 91.6
        & 94.0, 95.7
        & 94.6, 96.1
        & 93.5, 95.1
        & \textcolor{blue}{94.7, 96.5}
        & \textcolor{red}{95.5, 97.1} \\

        \midrule

        \multicolumn{10}{c}{Pixel-level (AUROC$\uparrow$ (\%), AP$\uparrow$ (\%))} \\
        \midrule

        MVTec-AD
        & 82.3\cmrcstd{1.5}, 18.2\cmrcstd{1.2}
        & 87.6\cmrcstd{1.2}, 40.8\cmrcstd{1.1}
        & 91.2\cmrcstd{0.9}, 36.3\cmrcstd{1.1}
        & 90.9\cmrcstd{0.8}, 33.3\cmrcstd{0.7}
        & 88.8\cmrcstd{0.7}, 41.7\cmrcstd{0.9}
        & 91.2\cmrcstd{0.4}, \textcolor{blue}{46.9\cmrcstd{0.8}}
        & \textcolor{blue}{91.3\cmrcstd{0.8}}, 38.9\cmrcstd{0.7}
        & 90.4\cmrcstd{0.5}, 41.0\cmrcstd{0.9}
        & \textcolor{red}{92.1\cmrcstd{0.4}, 49.1\cmrcstd{0.7}} \\

        VisA
        & 73.2\cmrcstd{2.0}, 5.4\cmrcstd{1.2}
        & 94.2\cmrcstd{0.8}, 25.8\cmrcstd{1.2}
        & 94.0\cmrcstd{0.8}, 18.3\cmrcstd{1.1}
        & 74.6\cmrcstd{1.2}, 13.8\cmrcstd{1.0}
        & \textcolor{blue}{95.7\cmrcstd{0.7}}, \textcolor{red}{30.8\cmrcstd{0.9}}
        & 95.6\cmrcstd{0.6}, 27.2\cmrcstd{1.1}
        & 95.4\cmrcstd{0.7}, 25.5\cmrcstd{1.0}
        & \textcolor{blue}{95.7\cmrcstd{0.5}}, \textcolor{blue}{28.4\cmrcstd{1.0}}
        & \textcolor{red}{95.8\cmrcstd{0.6}}, \textcolor{blue}{28.4\cmrcstd{0.8}} \\

        BTAD
        & 71.4\cmrcstd{2.1}, 11.2\cmrcstd{2.2}
        & 91.3\cmrcstd{1.0}, 32.9\cmrcstd{2.0}
        & 91.7\cmrcstd{1.0}, 23.3\cmrcstd{1.9}
        & 92.5\cmrcstd{0.9}, 40.2\cmrcstd{1.7}
        & 93.7\cmrcstd{0.8}, 46.9\cmrcstd{1.5}
        & 95.1\cmrcstd{0.7}, \textcolor{blue}{47.9\cmrcstd{1.5}}
        & \textcolor{blue}{96.4\cmrcstd{0.6}}, 46.5\cmrcstd{1.4}
        & 92.8\cmrcstd{0.9}, 47.6\cmrcstd{1.3}
        & \textcolor{red}{97.4\cmrcstd{0.6}, 50.1\cmrcstd{1.4}} \\

        KSDD2
        & 94.1\cmrcstd{0.8}, 17.4\cmrcstd{1.7}
        & 97.7\cmrcstd{0.6}, 66.1\cmrcstd{1.2}
        & 99.0\cmrcstd{0.4}, 48.2\cmrcstd{1.5}
        & 99.0\cmrcstd{0.4}, 42.3\cmrcstd{1.6}
        & 97.6\cmrcstd{0.6}, 59.4\cmrcstd{1.3}
        & \textcolor{blue}{99.4\cmrcstd{0.3}, 68.4\cmrcstd{1.1}}
        & \textcolor{blue}{99.4\cmrcstd{0.3}}, 55.2\cmrcstd{1.4}
        & 98.0\cmrcstd{0.5}, 63.9\cmrcstd{1.2}
        & \textcolor{red}{99.5\cmrcstd{0.6}, 68.5\cmrcstd{1.2}} \\

        RSDD
        & 95.4\cmrcstd{0.8}, 3.7\cmrcstd{1.8}
        & 99.4\cmrcstd{0.3}, 35.6\cmrcstd{1.7}
        & 99.4\cmrcstd{0.3}, 23.5\cmrcstd{1.9}
        & 99.1\cmrcstd{0.4}, 19.9\cmrcstd{1.0}
        & \textcolor{blue}{99.7\cmrcstd{0.2}}, 35.5\cmrcstd{1.1}
        & 99.6\cmrcstd{0.2}, \textcolor{red}{37.3\cmrcstd{1.1}}
        & 99.6\cmrcstd{0.2}, 27.5\cmrcstd{1.2}
        & \textcolor{red}{99.8\cmrcstd{0.2}}, \textcolor{blue}{36.0\cmrcstd{1.1}}
        & \textcolor{red}{99.8\cmrcstd{0.2}}, \textcolor{blue}{36.0\cmrcstd{1.1}} \\

        DAGM
        & 79.4\cmrcstd{2.3}, 3.2\cmrcstd{2.4}
        & 99.2\cmrcstd{0.3}, 48.2\cmrcstd{1.8}
        & 97.2\cmrcstd{0.7}, 28.4\cmrcstd{2.0}
        & 98.7\cmrcstd{0.5}, 27.2\cmrcstd{2.0}
        & 99.1\cmrcstd{0.3}, \textcolor{blue}{48.7\cmrcstd{1.7}}
         & \textcolor{blue}{99.4\cmrcstd{0.3}},   45.9\cmrcstd{1.8}
        & 98.0\cmrcstd{0.5}, 32.9\cmrcstd{1.9}
        & \textcolor{blue}{99.4\cmrcstd{0.2}}, 47.9\cmrcstd{1.7}
        & \textcolor{red}{99.5\cmrcstd{0.4}, 48.8\cmrcstd{1.7}} \\

        DTD-Synthetic
        & 82.5\cmrcstd{1.6}, 11.6\cmrcstd{1.9}
        & 96.6\cmrcstd{0.7}, 67.3\cmrcstd{1.3}
        & 97.9\cmrcstd{0.5}, 55.8\cmrcstd{1.5}
        & 97.5\cmrcstd{0.6}, 51.4\cmrcstd{1.6}
        & 95.9\cmrcstd{0.7}, 57.8\cmrcstd{1.4}
        & \textcolor{blue}{98.4\cmrcstd{0.5}, 67.7\cmrcstd{1.2}}
        & 97.6\cmrcstd{0.5}, 61.8\cmrcstd{1.4}
        & 97.8\cmrcstd{0.5}, 66.3\cmrcstd{1.3}
        & \textcolor{red}{98.6\cmrcstd{0.3}, 71.3\cmrcstd{1.1}} \\

        \rowcolor{rowblue}
        Mean
        & 82.6, 10.1
        & 95.1, 45.2
        & 95.8, 33.4
        & 93.2, 32.6
        & 95.8, 45.9
        & \textcolor{blue}{97.0, 48.8}
        & 96.8, 41.2
        & 96.3, 47.3
        & \textcolor{red}{97.5, 50.3} \\

        \bottomrule
    \end{tabular}
    }
    \endgroup
\end{table*}
\begin{table*}[t]
    \centering
    \caption{{{Performance on medical anomaly detection benchmarks. We compare CMRC with representative zero-shot anomaly detection methods, including WinCLIP~\citep{jeong2023winclip}, APRIL-GAN~\citep{chen2023aprilgan}, CLIP-AD~\citep{chen2023clipad}, AnomalyCLIP~\citep{zhou2024anomalyclip}, AdaCLIP~\citep{cao2024adaclip}, Bayes-PFL~\citep{qu2025bayespfl}, AdaptCLIP~\citep{gao2026adaptclip}, and VisualAD~\citep{hou2026visualad}. Image-level and pixel-level results are reported as AUROC (\%) and AP (\%) (mean$\pm$std), where higher is better. Best results are in red and second best results in blue.}}}
    \label{tab:medical}
    \begingroup
    \footnotesize
    \newcommand{\cmrcstd}[1]{{\scriptsize$\pm$#1}}
    \renewcommand{\arraystretch}{1.18}
    \setlength{\tabcolsep}{3.3pt}
    \resizebox{\textwidth}{!}{
    \begin{tabular}{lccccccccc}
        \toprule

        \multirow{2}{*}{Dataset} & {WinCLIP} & {APRIL-GAN} & {CLIP-AD} & AnomalyCLIP & AdaCLIP & Bayes-PFL & AdaptCLIP & VisualAD & CMRC \\

        & \src{CVPR 2023} & \src{arXiv 2023} & \src{arXiv 2023} & \src{ICLR 2024} & \src{ECCV 2024} & \src{CVPR 2025} & \src{AAAI 2026} & \src{CVPR 2026} & \multicolumn{1}{c}{\src{Ours}} \\
        \midrule

        \multicolumn{10}{c}{Image-level (AUROC$\uparrow$ (\%), AP$\uparrow$ (\%))} \\
        \midrule

        HeadCT
        & 83.7\cmrcstd{0.9}, 81.6\cmrcstd{1.1}
        & 89.3\cmrcstd{0.7}, 89.4\cmrcstd{0.9}
        & 91.8\cmrcstd{0.6}, 91.2\cmrcstd{0.7}
        & \textcolor{red}{95.9\cmrcstd{0.4}, 96.5\cmrcstd{0.5}}
        & 90.6\cmrcstd{0.6}, 88.9\cmrcstd{0.7}
        & \textcolor{blue}{95.4\cmrcstd{0.4}}, \textcolor{blue}{92.2\cmrcstd{0.8}}
        & 92.6\cmrcstd{0.7}, 91.3\cmrcstd{0.6}
        & 91.6\cmrcstd{0.6}, 87.7\cmrcstd{0.8}
        & 93.6\cmrcstd{0.9}, 91.6\cmrcstd{1.0} \\

        BrainMRI
        & 92.0\cmrcstd{0.6}, 90.7\cmrcstd{0.8}
        & 89.5\cmrcstd{0.8}, 84.1\cmrcstd{1.0}
        & 91.2\cmrcstd{0.7}, 85.5\cmrcstd{0.9}
        & \textcolor{blue}{96.5\cmrcstd{0.4}}, 92.4\cmrcstd{0.7}
        & 92.9\cmrcstd{0.6}, 92.2\cmrcstd{0.7}
        & 95.2\cmrcstd{0.4}, \textcolor{red}{92.8\cmrcstd{0.6}}
        & 90.1\cmrcstd{0.7}, 88.5\cmrcstd{0.8}
        & \textcolor{red}{96.7\cmrcstd{0.4}}, \textcolor{blue}{92.6\cmrcstd{0.6}}
        & 95.4\cmrcstd{0.8}, \textcolor{blue}{92.6\cmrcstd{0.9}} \\

        Br35H
        & 80.5\cmrcstd{1.0}, 82.3\cmrcstd{1.0}
        & 93.1\cmrcstd{0.6}, 92.9\cmrcstd{0.7}
        & 90.8\cmrcstd{0.7}, 90.6\cmrcstd{0.8}
        & \textcolor{red}{97.4\cmrcstd{0.3}, 97.1\cmrcstd{0.4}}
        & 92.7\cmrcstd{0.5}, 91.6\cmrcstd{0.7}
        & 95.8\cmrcstd{0.4}, 92.8\cmrcstd{0.6}
        & 94.8\cmrcstd{0.4}, 94.1\cmrcstd{0.5}
        & 93.0\cmrcstd{0.5}, 91.2\cmrcstd{0.7}
        & \textcolor{blue}{95.9\cmrcstd{0.7}}, \textcolor{blue}{94.2\cmrcstd{0.6}} \\

        \rowcolor{rowblue}
        Mean
        & 85.4, 84.9
        & 90.6, 88.8
        & 91.3, 89.1
        & \textcolor{red}{96.6, 95.3}
        & 92.1, 90.9
        & \textcolor{blue}{95.5}, 92.6
        & 92.5, 91.3
        & 93.8, 90.5
        & 95.0, \textcolor{blue}{92.8} \\

        \midrule

        \multicolumn{10}{c}{Pixel-level (AUROC$\uparrow$ (\%), AP$\uparrow$ (\%))} \\
        \midrule

        ISIC
        & 83.3\cmrcstd{1.4}, 62.4\cmrcstd{1.8}
        & 85.8\cmrcstd{1.3}, 69.8\cmrcstd{1.7}
        & 89.6\cmrcstd{1.0}, 78.3\cmrcstd{1.4}
        & 88.7\cmrcstd{1.1}, 74.8\cmrcstd{1.5}
        & 81.7\cmrcstd{1.5}, 61.3\cmrcstd{1.9}
        & \textcolor{blue}{91.0\cmrcstd{1.2}, 81.3\cmrcstd{1.8}}
        & 89.4\cmrcstd{1.0}, 77.5\cmrcstd{1.4}
        & 84.3\cmrcstd{1.2}, 68.9\cmrcstd{1.7}
        & \textcolor{red}{91.4\cmrcstd{0.9}, 82.0\cmrcstd{1.7}} \\

        CVC-ColonDB
        & 64.8\cmrcstd{2.5}, 14.3\cmrcstd{2.8}
        & 78.4\cmrcstd{1.8}, 23.2\cmrcstd{2.4}
        & 80.3\cmrcstd{1.6}, 25.7\cmrcstd{2.3}
        & 83.2\cmrcstd{1.5}, \textcolor{blue}{33.3\cmrcstd{2.1}}
        & 75.0\cmrcstd{1.9}, 22.8\cmrcstd{2.4}
        & 81.8\cmrcstd{1.4}, 31.9\cmrcstd{2.1}
        & \textcolor{blue}{84.5\cmrcstd{1.3}}, 33.0\cmrcstd{2.1}
        & 77.5\cmrcstd{1.7}, 26.5\cmrcstd{2.3}
        & \textcolor{red}{84.8\cmrcstd{1.0}, 35.5\cmrcstd{2.1}} \\

        CVC-ClinicDB
        & 70.7\cmrcstd{2.0}, 19.4\cmrcstd{2.4}
        & 86.0\cmrcstd{1.4}, 44.8\cmrcstd{2.1}
        & 85.4\cmrcstd{1.3}, 40.1\cmrcstd{2.2}
        & 85.9\cmrcstd{1.2}, 41.2\cmrcstd{2.1}
        & 83.2\cmrcstd{1.4}, 37.3\cmrcstd{2.2}
        & \textcolor{blue}{89.0\cmrcstd{0.6}, 51.2\cmrcstd{1.9}}
        & 85.9\cmrcstd{1.2}, 40.2\cmrcstd{2.1}
        & 86.3\cmrcstd{1.2}, 38.4\cmrcstd{2.2}
        & \textcolor{red}{90.3\cmrcstd{1.1}, 55.0\cmrcstd{1.9}} \\

        Endo
        & 68.2\cmrcstd{2.2}, 23.8\cmrcstd{1.8}
        & 84.1\cmrcstd{1.5}, 47.9\cmrcstd{1.6}
        & 86.2\cmrcstd{1.3}, 50.0\cmrcstd{1.6}
        & 86.4\cmrcstd{1.2}, 49.7\cmrcstd{1.3}
        & 81.3\cmrcstd{1.5}, 44.8\cmrcstd{1.0}
        & \textcolor{blue}{88.7\cmrcstd{0.5}, 57.7\cmrcstd{1.1}}
        & 88.4\cmrcstd{1.1}, 52.4\cmrcstd{1.3}
        & 85.0\cmrcstd{1.3}, 46.6\cmrcstd{1.2}
        & \textcolor{red}{90.7\cmrcstd{1.1}, 63.0\cmrcstd{1.0}} \\

        Kvasir
        & 69.8\cmrcstd{2.1}, 27.5\cmrcstd{2.4}
        & 80.2\cmrcstd{1.7}, 47.6\cmrcstd{2.1}
        & 81.0\cmrcstd{1.5}, 43.5\cmrcstd{2.2}
        & 81.8\cmrcstd{1.4}, 41.5\cmrcstd{2.2}
        & 79.4\cmrcstd{1.6}, 45.0\cmrcstd{2.1}
        & 84.1\cmrcstd{1.3}, \textcolor{blue}{51.3\cmrcstd{1.9}}
        & \textcolor{blue}{86.4\cmrcstd{1.1}}, 47.8\cmrcstd{2.0}
        & 80.6\cmrcstd{1.5}, 47.8\cmrcstd{2.0}
        & \textcolor{red}{89.7\cmrcstd{0.9}, 61.8\cmrcstd{1.8}} \\

        \rowcolor{rowblue}
        Mean
        & 71.4, 29.5
        & 82.9, 46.7
        & 84.5, 47.5
        & 85.2, 48.1
        & 80.1, 42.2
        & \textcolor{blue}{86.9, 54.7}
        & \textcolor{blue}{86.9}, 50.2
        & 82.7, 45.6
        & \textcolor{red}{89.4, 59.5} \\

        \bottomrule
    \end{tabular}
    }
    \endgroup
\end{table*}
 \textbf{Quantitative comparison on industrial cross-domain benchmarks.}
As shown in Table~\ref{tab:industrial}, our method achieves the best overall 
mean performance on industrial datasets, with image-level means of 
{95.5\%/97.1\% and pixel-level means of
97.5\%/50.3\% (AUROC/AP).}  
Compared with the second best method in terms of the industrial mean, CMRC achieves 
{gains of 0.8/0.6 percentage points (image-level) and
0.5/1.5 percentage points (pixel-level)}, and consistently outperforms 
prompt-ensemble and prompt-optimization methods such as WinCLIP~\citep{jeong2023winclip}, 
AnomalyCLIP~\citep{zhou2024anomalyclip}, AdaCLIP~\citep{cao2024adaclip}, and CLIP-AD~\citep{chen2023clipad}. {SRC effectively suppresses} over-sensitivity to domain-specific textures via spectral enhancement. When 
imaging conditions and material textures shift the frequency statistics across 
domains, SRC stabilizes local high-frequency and periodic responses through 
multi-scale frequency gating while suppressing background noise. Meanwhile, 
DPRM provides a stable reference system via prototype anchoring, effectively 
mitigating drift in the score scale.

\textbf{Quantitative comparison on medical cross-domain benchmarks.}
Table~\ref{tab:medical} shows that our method brings {larger} gains 
on medical pixel-level tasks, achieving {{pixel-level means} of 89.4\%/59.5\%
and outperforming all competing methods by at least
2.5/4.8 percentage points (AUROC/AP)}. {At the image level}, CMRC remains competitive across all metrics, 
while its {strongest} advantages are on pixel-level medical localization. This advantage is consistent with typical challenges in medical imaging, where lesions exhibit low contrast, blurred boundaries, and interference from illumination artifacts, all of which demand stable local responses that are best supported by calibrated pixel-level representations.
\newcommand{\stdblank}{\ensuremath{\pm\,\underline{\hspace{0.8em}}}}

\begin{table}[t]
    \centering
    \caption{{Comparison of Untuned-F1 and F1max under fixed-threshold cross-domain deployment. Untuned-F1 applies the source threshold that maximizes F1 on the source domain directly to target-domain scores without recalibration; F1max uses the target threshold that maximizes F1 on the target domain. Per-dataset results are reported as mean$\pm$std over five random seeds. Higher is better. Best results are shown in red, second best in blue.}}
    \label{tab:untuned_f1_f1max}
    \begingroup
    \footnotesize
    \newcommand{\cmrcstd}[1]{{\scriptsize$\pm$#1}}
    \setlength{\tabcolsep}{2.0pt}
    \renewcommand{\arraystretch}{1.06}
    \resizebox{0.85\columnwidth}{!}{
    \begin{tabular}{lcccccc}
        \toprule
        Dataset & AnomalyCLIP & AdaCLIP & Bayes-PFL & AdaptCLIP & VisualAD & CMRC \\
        \midrule
        \multicolumn{7}{c}{Image-level (Untuned-F1 (\%), F1max (\%))} \\
        \midrule

        MVTec-AD
        & 83.2\cmrcstd{1.1}, 92.5\cmrcstd{0.8}
        & 83.1\cmrcstd{1.0}, \textcolor{blue}{92.9\cmrcstd{0.7}}
        & 84.3\cmrcstd{0.8}, 92.0\cmrcstd{0.8}
        & 79.2\cmrcstd{1.3}, 92.7\cmrcstd{0.7}
        & \textcolor{blue}{86.2\cmrcstd{0.7}}, 92.8\cmrcstd{0.7}
        & \textcolor{red}{88.1\cmrcstd{0.6}}, \textcolor{red}{93.0\cmrcstd{0.6}} \\

        BTAD
        & 47.4\cmrcstd{2.6}, 86.3\cmrcstd{1.0}
        & 42.3\cmrcstd{2.8}, 87.3\cmrcstd{0.9}
        & \textcolor{blue}{71.4\cmrcstd{1.7}}, 90.1\cmrcstd{0.8}
        & 33.0\cmrcstd{3.1}, 90.4\cmrcstd{0.8}
        & 51.2\cmrcstd{2.3}, \textcolor{blue}{93.9\cmrcstd{0.7}}
        & \textcolor{red}{83.7\cmrcstd{2.1}}, \textcolor{red}{94.9\cmrcstd{0.7}} \\

        KSDD2
        & 71.0\cmrcstd{1.8}, 84.5\cmrcstd{1.0}
        & 80.4\cmrcstd{1.3}, 92.7\cmrcstd{0.6}
        & 85.1\cmrcstd{1.0}, 92.6\cmrcstd{0.6}
        & 68.0\cmrcstd{1.9}, 89.4\cmrcstd{0.8}
        & \textcolor{blue}{86.9\cmrcstd{0.9}}, \textcolor{red}{93.2\cmrcstd{0.6}}
        & \textcolor{red}{88.6\cmrcstd{1.1}}, \textcolor{blue}{93.0\cmrcstd{0.6}} \\

        RSDD
        & 75.1\cmrcstd{1.7}, 80.3\cmrcstd{1.2}
        & 79.3\cmrcstd{1.4}, 92.7\cmrcstd{0.6}
        & 89.0\cmrcstd{0.9}, 92.9\cmrcstd{0.8}
        & 72.0\cmrcstd{1.8}, 93.5\cmrcstd{0.6}
        & \textcolor{red}{93.6\cmrcstd{0.6}}, \textcolor{red}{95.3\cmrcstd{0.5}}
        & \textcolor{blue}{91.0\cmrcstd{1.8}}, \textcolor{blue}{94.6\cmrcstd{0.8}} \\

        DAGM
        & 82.2\cmrcstd{1.2}, 94.8\cmrcstd{0.7}
        & \textcolor{blue}{87.0\cmrcstd{0.9}}, 96.1\cmrcstd{0.6}
        & 85.6\cmrcstd{0.8}, 97.2\cmrcstd{0.6}
        & 72.8\cmrcstd{1.6}, 94.7\cmrcstd{0.7}
        & 78.0\cmrcstd{1.4}, \textcolor{blue}{97.7\cmrcstd{0.5}}
        & \textcolor{red}{89.0\cmrcstd{1.0}}, \textcolor{red}{97.8\cmrcstd{0.5}} \\

        DTD
        & 84.1\cmrcstd{1.0}, 94.2\cmrcstd{0.7}
        & 78.0\cmrcstd{1.5}, 95.0\cmrcstd{0.6}
        & \textcolor{blue}{85.8\cmrcstd{0.8}}, \textcolor{blue}{96.9\cmrcstd{0.6}}
        & 56.3\cmrcstd{2.2}, 93.5\cmrcstd{0.7}
        & 85.2\cmrcstd{1.0}, 96.4\cmrcstd{0.5}
        & \textcolor{red}{88.2\cmrcstd{1.7}}, \textcolor{red}{97.6\cmrcstd{0.5}} \\

        HeadCT
        & 66.0\cmrcstd{2.1}, \textcolor{blue}{92.0\cmrcstd{0.7}}
        & 66.0\cmrcstd{2.0}, 84.8\cmrcstd{0.9}
        & \textcolor{blue}{79.4\cmrcstd{1.4}}, \textcolor{red}{92.5\cmrcstd{0.7}}
        & 66.8\cmrcstd{2.2}, 85.3\cmrcstd{0.9}
        & \textcolor{red}{84.0\cmrcstd{1.2}}, 88.8\cmrcstd{0.8}
        & 77.1\cmrcstd{1.5}, \textcolor{red}{92.5\cmrcstd{1.0}} \\

        BrainMRI
        & 74.2\cmrcstd{1.7}, 91.5\cmrcstd{0.8}
        & 76.2\cmrcstd{1.5}, 88.4\cmrcstd{0.9}
        & 74.0\cmrcstd{1.6}, \textcolor{blue}{92.2\cmrcstd{0.7}}
        & 75.0\cmrcstd{1.8}, 85.5\cmrcstd{0.9}
        & \textcolor{red}{78.8\cmrcstd{1.3}}, \textcolor{red}{92.8\cmrcstd{0.7}}
        & \textcolor{blue}{77.1\cmrcstd{1.2}}, \textcolor{blue}{92.2\cmrcstd{1.0}} \\

        Br35H
        & 85.6\cmrcstd{1.1}, 91.6\cmrcstd{0.7}
        & 85.2\cmrcstd{1.2}, 85.9\cmrcstd{0.9}
        & \textcolor{blue}{86.7\cmrcstd{0.9}}, \textcolor{red}{92.9\cmrcstd{0.7}}
        & 77.9\cmrcstd{1.6}, 89.9\cmrcstd{0.8}
        & 85.0\cmrcstd{1.0}, 88.1\cmrcstd{0.8}
        & \textcolor{red}{88.2\cmrcstd{1.1}}, \textcolor{blue}{91.8\cmrcstd{0.9}} \\

        \rowcolor{rowblue}
        Mean & 74.3, 89.7 & 75.3, 90.6 & \textcolor{blue}{82.4}, \textcolor{blue}{93.3} & 66.8, 90.5 & 81.0, 93.2 & \textcolor{red}{85.7}, \textcolor{red}{94.2} \\
        \bottomrule
    \end{tabular}
    }
    \endgroup
\end{table}

\begin{table}[t]
    \centering
    \caption{{Comparison of Untuned-F1 and F1max under fixed-threshold cross-domain deployment. Untuned-F1 applies the source threshold that maximizes F1 on the source domain directly to target-domain anomaly maps without recalibration; F1max uses the target threshold that maximizes F1 on the target domain. Per-dataset results are reported as mean$\pm$std over five random seeds. Higher is better. Best results are shown in red, second best in blue.}}
    \label{tab:pixel_untuned_f1_f1max}
    \begingroup
    \footnotesize
    \newcommand{\cmrcstd}[1]{{\scriptsize$\pm$#1}}
    \setlength{\tabcolsep}{2.0pt}
    \renewcommand{\arraystretch}{1.06}
    \resizebox{0.85\columnwidth}{!}{
    \begin{tabular}{lcccccc}
        \toprule
        Dataset & AnomalyCLIP & AdaCLIP & Bayes-PFL & AdaptCLIP & VisualAD & CMRC \\
        \midrule
        \multicolumn{7}{c}{Pixel-level (Untuned-F1 (\%), F1max (\%))} \\
        \midrule

        MVTec-AD
        & 28.1\cmrcstd{1.4}, 37.9\cmrcstd{0.8}
        & 27.8\cmrcstd{1.5}, 44.3\cmrcstd{1.0}
        & \textcolor{blue}{31.6\cmrcstd{1.2}}, \textcolor{blue}{47.8\cmrcstd{0.9}}
        & 29.9\cmrcstd{1.5}, 44.3\cmrcstd{0.6}
        & 27.0\cmrcstd{1.4}, 43.2\cmrcstd{0.6}
        & \textcolor{red}{32.2\cmrcstd{1.1}}, \textcolor{red}{49.4\cmrcstd{0.8}} \\

        BTAD
        & 30.7\cmrcstd{2.3}, 46.3\cmrcstd{1.8}
        & 30.1\cmrcstd{2.4}, 49.8\cmrcstd{1.7}
        & 32.4\cmrcstd{2.0}, 51.8\cmrcstd{1.6}
        & 31.9\cmrcstd{2.2}, 49.3\cmrcstd{1.7}
        & \textcolor{blue}{33.4\cmrcstd{2.1}}, \textcolor{blue}{52.5\cmrcstd{1.5}}
        & \textcolor{red}{33.6\cmrcstd{1.8}}, \textcolor{red}{53.4\cmrcstd{1.4}} \\

        KSDD2
        & 38.7\cmrcstd{1.9}, 49.8\cmrcstd{1.7}
        & 40.6\cmrcstd{1.8}, 59.7\cmrcstd{1.4}
        & \textcolor{blue}{43.2\cmrcstd{1.5}}, \textcolor{blue}{63.5\cmrcstd{1.3}}
        & 40.8\cmrcstd{1.7}, 59.8\cmrcstd{1.4}
        & 42.3\cmrcstd{1.6}, 61.2\cmrcstd{1.3}
        & \textcolor{red}{44.0\cmrcstd{1.4}}, \textcolor{red}{63.8\cmrcstd{1.3}} \\

        RSDD
        & 26.9\cmrcstd{2.2}, 29.5\cmrcstd{2.2}
        & 37.2\cmrcstd{2.1}, \textcolor{blue}{42.5\cmrcstd{2.0}}
        & \textcolor{red}{39.9\cmrcstd{1.8}}, 42.4\cmrcstd{1.9}
        & 35.0\cmrcstd{2.0}, 36.7\cmrcstd{2.1}
        & \textcolor{blue}{39.2\cmrcstd{1.9}}, 42.2\cmrcstd{1.9}
        & 37.5\cmrcstd{1.8}, \textcolor{red}{42.8\cmrcstd{1.9}} \\

        DAGM
        & 26.5\cmrcstd{2.1}, 36.5\cmrcstd{2.0}
        & 30.0\cmrcstd{2.0}, \textcolor{blue}{50.2\cmrcstd{1.8}}
        & 29.7\cmrcstd{1.7}, 48.7\cmrcstd{1.9}
        & 27.6\cmrcstd{1.9}, 40.3\cmrcstd{2.0}
        & \textcolor{red}{30.8\cmrcstd{1.8}}, 50.1\cmrcstd{1.8}
        & \textcolor{blue}{30.0\cmrcstd{1.6}}, \textcolor{red}{50.3\cmrcstd{1.8}} \\

        DTD
        & 33.9\cmrcstd{1.9}, 54.8\cmrcstd{1.7}
        & 35.6\cmrcstd{1.8}, 59.3\cmrcstd{1.6}
        & \textcolor{blue}{39.1\cmrcstd{1.6}}, \textcolor{blue}{65.3\cmrcstd{1.4}}
        & 36.8\cmrcstd{1.8}, 60.5\cmrcstd{1.6}
        & 37.7\cmrcstd{1.7}, 64.2\cmrcstd{1.5}
        & \textcolor{red}{39.6\cmrcstd{1.5}}, \textcolor{red}{69.2\cmrcstd{1.2}} \\

        ISIC
        & 57.8\cmrcstd{2.0}, 71.3\cmrcstd{1.7}
        & 49.5\cmrcstd{2.2}, 62.1\cmrcstd{1.9}
        & \textcolor{red}{58.9\cmrcstd{1.9}}, \textcolor{blue}{72.0\cmrcstd{1.6}}
        & 56.7\cmrcstd{2.1}, 71.2\cmrcstd{1.6}
        & 50.2\cmrcstd{2.2}, 66.4\cmrcstd{1.8}
        & \textcolor{blue}{58.1\cmrcstd{1.8}}, \textcolor{red}{76.2\cmrcstd{1.7}} \\

        CVC-ColonDB
        & \textcolor{blue}{37.9\cmrcstd{2.7}}, \textcolor{blue}{39.7\cmrcstd{2.2}}
        & 25.4\cmrcstd{2.8}, 28.7\cmrcstd{2.5}
        & 35.8\cmrcstd{2.4}, 38.4\cmrcstd{2.2}
        & 37.4\cmrcstd{2.6}, 39.4\cmrcstd{2.2}
        & 31.0\cmrcstd{2.6}, 34.5\cmrcstd{2.3}
        & \textcolor{red}{38.4\cmrcstd{2.3}}, \textcolor{red}{41.2\cmrcstd{2.2}} \\

        CVC-ClinicDB
        & 42.6\cmrcstd{2.4}, 45.5\cmrcstd{2.2}
        & 38.1\cmrcstd{2.5}, 40.7\cmrcstd{2.3}
        & \textcolor{blue}{50.1\cmrcstd{2.2}}, \textcolor{blue}{51.8\cmrcstd{2.0}}
        & 40.9\cmrcstd{2.3}, 43.6\cmrcstd{2.2}
        & 44.3\cmrcstd{2.3}, 46.0\cmrcstd{2.1}
        & \textcolor{red}{52.6\cmrcstd{2.0}}, \textcolor{red}{55.0\cmrcstd{2.0}} \\

        Endo
        & 49.9\cmrcstd{2.2}, 53.5\cmrcstd{2.0}
        & 42.4\cmrcstd{2.4}, 46.1\cmrcstd{2.2}
        & \textcolor{blue}{55.0\cmrcstd{2.0}}, \textcolor{blue}{57.8\cmrcstd{1.9}}
        & 54.6\cmrcstd{2.0}, 56.0\cmrcstd{1.9}
        & 50.1\cmrcstd{2.2}, 51.2\cmrcstd{2.1}
        & \textcolor{red}{60.6\cmrcstd{1.8}}, \textcolor{red}{61.2\cmrcstd{2.0}} \\

        Kvasir
        & 48.7\cmrcstd{2.3}, 49.6\cmrcstd{2.1}
        & 44.5\cmrcstd{2.4}, 46.9\cmrcstd{2.2}
        & 51.0\cmrcstd{2.1}, 53.6\cmrcstd{2.0}
        & \textcolor{blue}{52.8\cmrcstd{2.1}}, \textcolor{blue}{55.1\cmrcstd{1.9}}
        & 45.8\cmrcstd{2.3}, 47.5\cmrcstd{2.2}
        & \textcolor{red}{59.3\cmrcstd{1.9}}, \textcolor{red}{61.2\cmrcstd{2.1}} \\

        \rowcolor{rowblue}
        Mean & 38.3, 46.8 & 36.5, 48.2 & \textcolor{blue}{42.4}, \textcolor{blue}{53.9} & 40.4, 50.6 & 39.3, 50.8 & \textcolor{red}{44.2}, \textcolor{red}{56.7} \\
        \bottomrule
    \end{tabular}
    }
    \endgroup
\end{table}
\textbf{Fixed-threshold cross-domain deployment.}
{{{The F1max results in Tables~\ref{tab:untuned_f1_f1max}
and~\ref{tab:pixel_untuned_f1_f1max}} are computed by sweeping the threshold on each target domain to find the best possible F1, which is the standard practice in recent CLIP-based AD works~\citep{qu2025bayespfl,zhou2024anomalyclip,cao2024adaclip}.} However, strict source-only deployment requires the threshold to be selected on the source domain and transferred directly to unseen target domains, and recent work~\citep{biased_eval} has cautioned that threshold sweeping on the target domain can substantially inflate reported performance. We thus report Untuned-F1 in Table~\ref{tab:untuned_f1_f1max}, where the threshold is selected to maximize F1 on the source domain and transferred directly to target datasets containing normal samples, alongside the conventional F1max under target-domain threshold sweeping.}

{As shown in Table~\ref{tab:untuned_f1_f1max},} {CMRC achieves the highest mean Untuned-F1 of 85.7\%, exceeding
Bayes-PFL by 3.3 percentage points, and the highest mean F1max
of 94.2\%. However, it does not perform best on every dataset.
On RSDD, its Untuned-F1 is 91.0\%, below VisualAD's 93.6\%,
indicating that the average advantage does not imply uniformly
better threshold transfer across targets.} The gap between F1max and Untuned-F1 is {especially large} for VisualAD on BTAD, where F1max reaches 93.9\% but Untuned-F1 falls to 51.2\% under direct source-threshold transfer, indicating large cross-domain score drift. CMRC reaches 83.7\% Untuned-F1 and 94.9\% F1max on the same target. {Table~\ref{tab:pixel_untuned_f1_f1max} further evaluates
pixel-level threshold transfer. CMRC achieves mean
Untuned-F1/F1max of 44.2\%/56.7\%, compared with
42.4\%/53.9\% for Bayes-PFL. Its Untuned-F1 is highest
on eight of the eleven targets, although it falls behind
the best competing results on RSDD, DAGM, and ISIC.}}

\begin{figure}[t]
    \centering
    \includegraphics[width=0.9\linewidth]{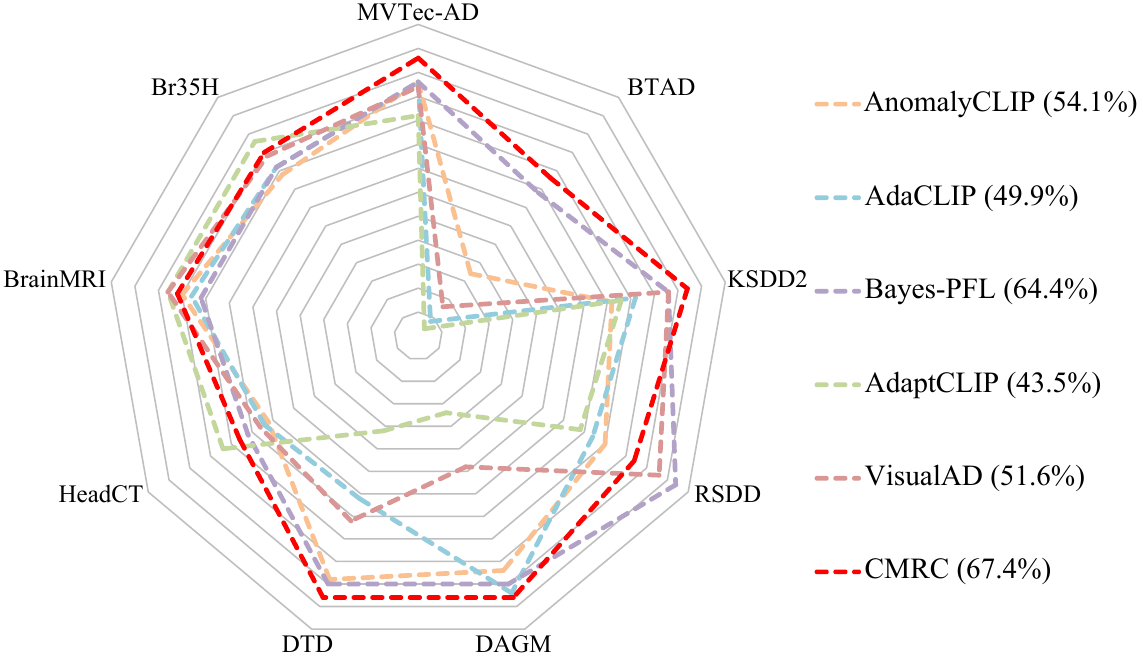}
    \caption{{Radar chart of Untuned-F1 under 95\% source specificity across industrial and medical target datasets, where the threshold is fixed at the source 95\% specificity point before transfer. Higher is better, and each spoke corresponds to one target dataset. Parenthesized values denote normalized radar area. Under this stricter source-derived operating point, CMRC maintains more stable decisions and remains competitive or superior on most datasets.}}
    \label{fig:untuned_f1_95spec}
\end{figure}

\begin{figure}[t]
    \centering
    \includegraphics[width=\linewidth]{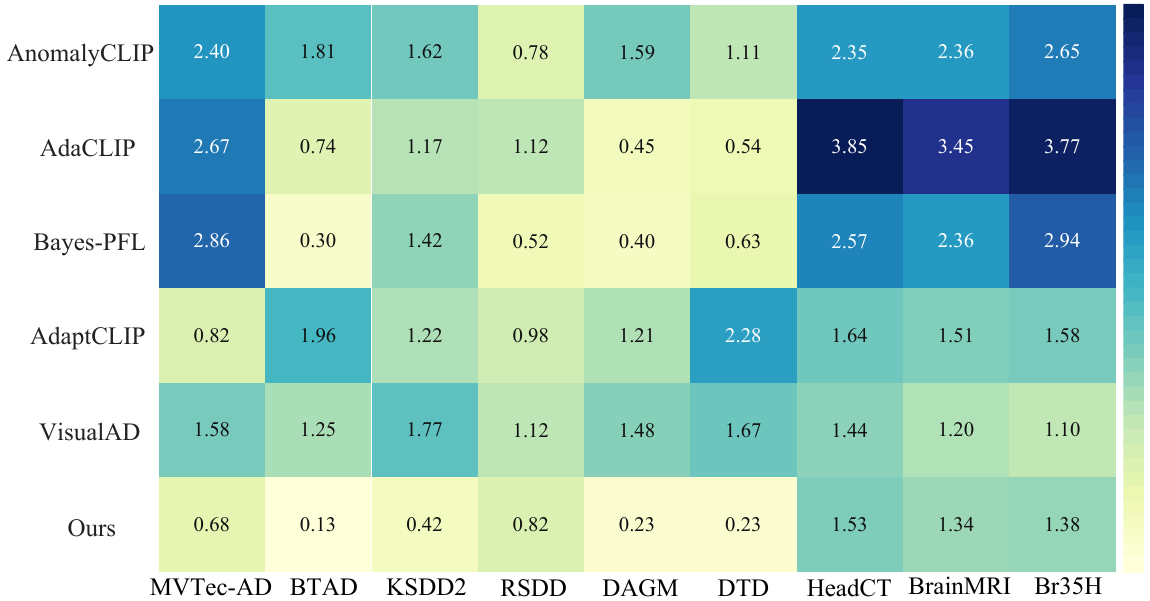}
    \caption{Cross-domain normalized score drift of normal samples from VisA to industrial and medical target datasets, measured as the difference between the mean image-level scores of source- and target-domain normal samples {in units of each method's own source-domain standard deviation.} {Lower values indicate smaller shift relative to each method's own source-score variability.}}
    
    \label{fig:normal_shift}
\end{figure}

\begin{figure*}[!t]
    \centering
    \includegraphics[width=0.96\linewidth]{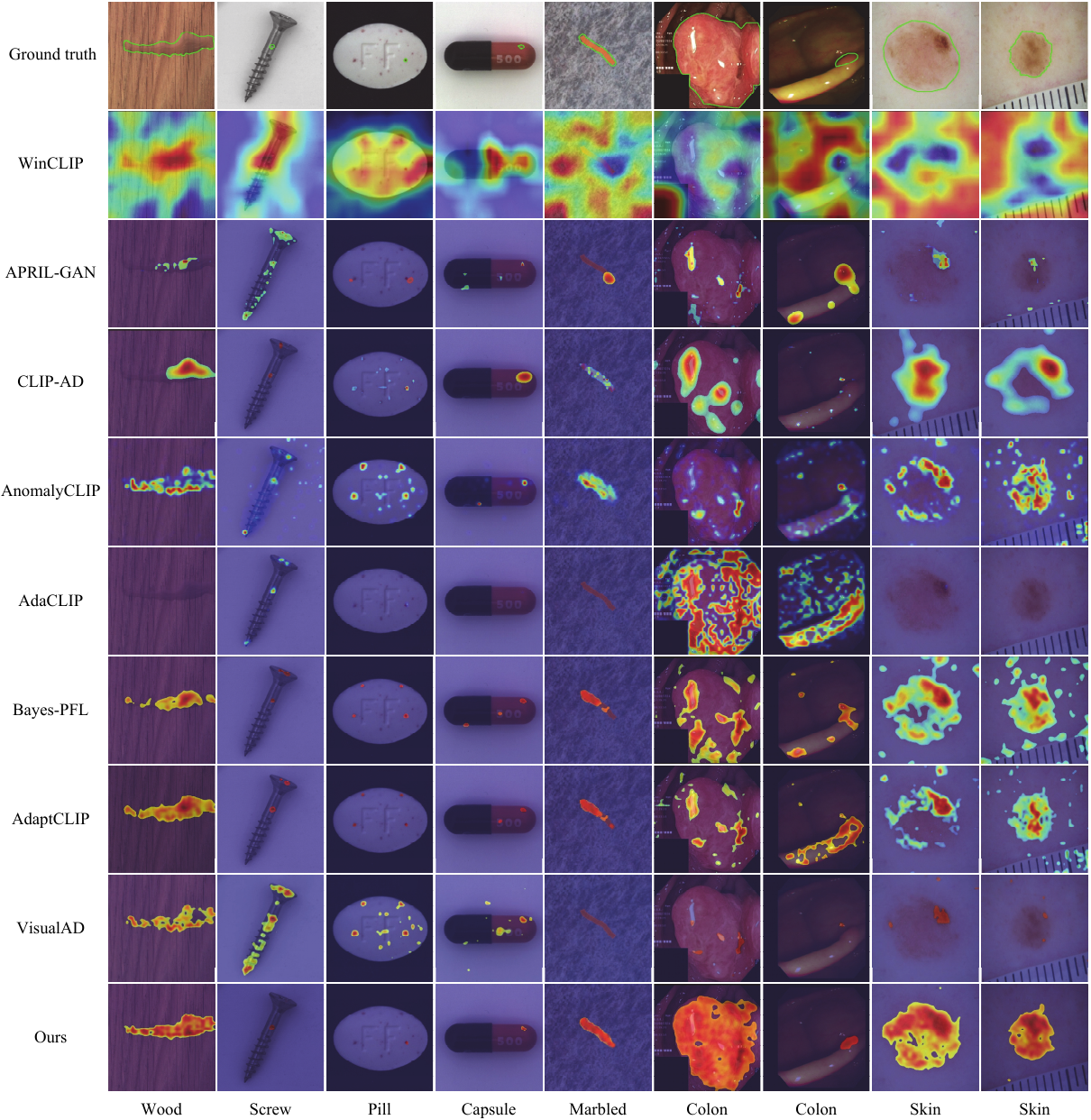}
    \caption{Qualitative comparison of anomaly segmentation across ZSAD methods on industrial benchmarks (MVTec-AD, DTD-Synthetic) and medical benchmarks (Kvasir, CVC-ColonDB, ISIC). CMRC produces cleaner anomaly maps with better background suppression and boundaries more consistent with the Ground truth.}
    \label{fig:Vsmain2}
\end{figure*}

{Beyond the threshold examined above, we further test a stricter setting. {{For each method, we select the threshold at the 95\% specificity operating point on the source validation split (i.e., the score cutoff that yields a 5\% false-positive rate on source validation normal samples) and apply it directly to the target domain without any recalibration.}} Fig.~\ref{fig:untuned_f1_95spec} shows that CMRC maintains more stable Untuned-F1 under 95\% source specificity across most industrial and medical targets, indicating that its decision scores remain usable even under a conservative false-positive constraint.}

{{Fig.~\ref{fig:normal_shift} further reports the normalized cross-domain score drift of
normal samples for each target dataset. Cross-domain score shifts
can reduce the effectiveness of source-selected thresholds on
unseen targets.
Since the drift is normalized by each method's own source-domain
standard deviation, it is interpreted as a within-method stability
diagnostic rather than an absolute cross-method comparison.
The Untuned-F1 results provide complementary evidence that CMRC
improves fixed-threshold detection performance across most
evaluated targets.}}



\begin{figure}[t]
    \centering
    \includegraphics[width=0.95\linewidth]{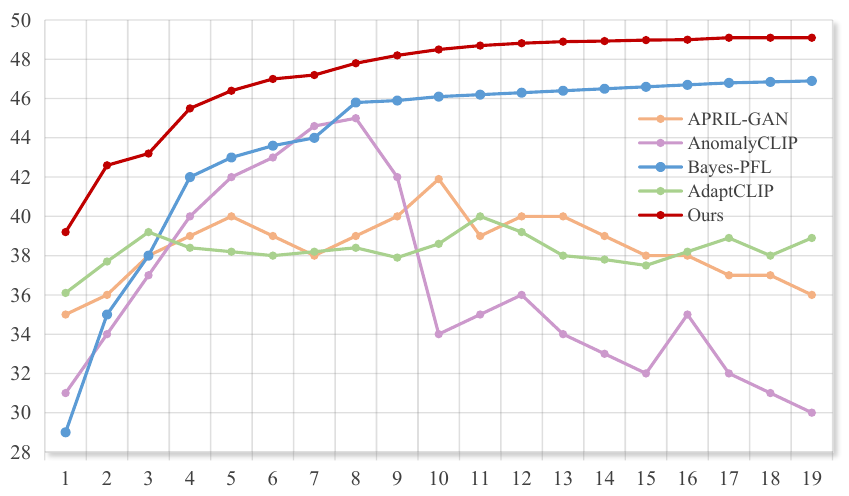}
    \caption{{Pixel-level AP (\%) on MVTec-AD across training epochs. Our method consistently achieves higher pixel-level AP and converges to a better performance level than the compared methods throughout training.}}
    \label{fig:Piexel-level}
\end{figure}

\begin{table}[t]
    \centering
    \caption{Backbone generalization on the VisA$\rightarrow$MVTec-AD setting. We evaluate Bayes-PFL and CMRC under three frozen CLIP ViT backbones to verify that CMRC's calibration design remains effective across different backbone capacities. For ViT-B/16 and ViT-B/32, patch features are extracted from layers $\{3,6,9,12\}$; for ViT-L/14@336px, layers $\{6,12,18,24\}$ are used. Image-level and pixel-level results are reported as AUROC (\%), AP (\%), and F1max (\%); Image-Untuned-F1 (\%) applies the source threshold that maximizes F1 on the source domain directly to the target domain without recalibration. Higher is better. Best results in red, second best in blue.}
    \label{tab:backbone_generalization_mvtec}
    \setlength{\tabcolsep}{3.5pt}
    \renewcommand{\arraystretch}{1.12}
    \resizebox{\linewidth}{!}{
    \begin{tabular}{llccc}
        \toprule
        Backbone & Method
        & \makecell[c]{Image-level\\(AUROC, AP, F1max)}
        & \makecell[c]{Pixel-level\\(AUROC, AP, F1max)}
        & \makecell[c]{Untuned-F1} \\
        \midrule

        \multirow{2}{*}{CLIP ViT-B/32}
        & Bayes-PFL
        & 83.7{\scriptsize$\pm 1.2$},
          91.8{\scriptsize$\pm 1.0$},
          88.6{\scriptsize$\pm 0.9$}
        & 88.7{\scriptsize$\pm 0.9$},
          34.1{\scriptsize$\pm 1.4$},
          37.3{\scriptsize$\pm 1.5$}
        & 82.0{\scriptsize$\pm 1.6$} \\

        & CMRC
        & 84.7{\scriptsize$\pm 0.9$},
          92.0{\scriptsize$\pm 0.8$},
          89.0{\scriptsize$\pm 0.8$}
        & 88.9{\scriptsize$\pm 0.7$},
          34.5{\scriptsize$\pm 1.2$},
          38.5{\scriptsize$\pm 1.3$}
        & 82.7{\scriptsize$\pm 1.3$} \\

        \midrule

        \multirow{2}{*}{CLIP ViT-B/16}
        & Bayes-PFL
        & 83.1{\scriptsize$\pm 1.1$},
          91.9{\scriptsize$\pm 0.9$},
          88.7{\scriptsize$\pm 1.0$}
        & 89.2{\scriptsize$\pm 0.8$},
          37.3{\scriptsize$\pm 1.2$},
          40.2{\scriptsize$\pm 1.3$}
        & 80.8{\scriptsize$\pm 1.5$} \\

        & CMRC
        & 85.4{\scriptsize$\pm 0.9$},
          93.0{\scriptsize$\pm 0.7$},
          89.9{\scriptsize$\pm 0.8$}
        & 90.6{\scriptsize$\pm 0.7$},
          40.3{\scriptsize$\pm 1.0$},
          41.6{\scriptsize$\pm 1.1$}
        & 81.4{\scriptsize$\pm 1.2$} \\

        \midrule

        \multirow{2}{*}{CLIP ViT-L/14@336}
        & Bayes-PFL
        & \textcolor{blue}{
          91.6{\scriptsize$\pm 0.4$},
          95.7{\scriptsize$\pm 0.6$},
          92.0{\scriptsize$\pm 0.8$}}
        & \textcolor{blue}{
          91.2{\scriptsize$\pm 0.4$},
          46.9{\scriptsize$\pm 0.8$},
          47.8{\scriptsize$\pm 0.9$}}
        & \textcolor{blue}{
          84.3{\scriptsize$\pm 0.8$}} \\

        & CMRC
        & \textcolor{red}{
          93.1{\scriptsize$\pm 0.4$},
          96.9{\scriptsize$\pm 0.5$},
          93.0{\scriptsize$\pm 0.6$}}
        & \textcolor{red}{
          92.1{\scriptsize$\pm 0.4$},
          49.1{\scriptsize$\pm 0.7$},
          49.4{\scriptsize$\pm 0.8$}}
        & \textcolor{red}{
          88.1{\scriptsize$\pm 0.6$}} \\
        \bottomrule
    \end{tabular}}
\end{table}

\textbf{Backbone generalization.}
{Table~\ref{tab:backbone_generalization_mvtec} verifies that the 
calibration design of CMRC remains effective when the underlying 
CLIP backbone is changed. Across three frozen ViT backbones 
(ViT-B/32, ViT-B/16, and ViT-L/14@336px), CMRC consistently 
outperforms Bayes-PFL on all image-level and pixel-level metrics 
as well as on Untuned-F1. The improvement on Untuned-F1 grows 
with backbone capacity (+0.7\%, +0.6\%, and +3.8\% from B/32 to L/14), 
suggesting that stronger backbones better expose the 
threshold-transfer benefits brought by the calibration modules. 
Although absolute performance scales with backbone capacity for 
both methods, the relative gain of CMRC is preserved at every 
scale, indicating that the proposed calibration design is not 
tied to a specific backbone capacity and provides consistent 
improvements across backbones of varying expressiveness.}

\textbf{Qualitative comparison.}
Fig.~\ref{fig:Vsmain2} shows examples from industrial and medical domains. 
Compared with prior methods, our anomaly maps exhibit more complete coverage 
of anomalous regions with cleaner background suppression, and coherent 
responses even for subtle defects or blurry boundaries. This behavior is 
consistent with our multi-level evidence fusion design. Spectral stabilization improves 
local-cue reliability, prototype anchoring suppresses drift in score scale, and 
semantic calibration prevents imbalance in prompt strength across categories, resulting in more 
interpretable and consistent anomaly responses.

\begin{figure}[t]
    \centering
    \includegraphics[width=0.8\linewidth]{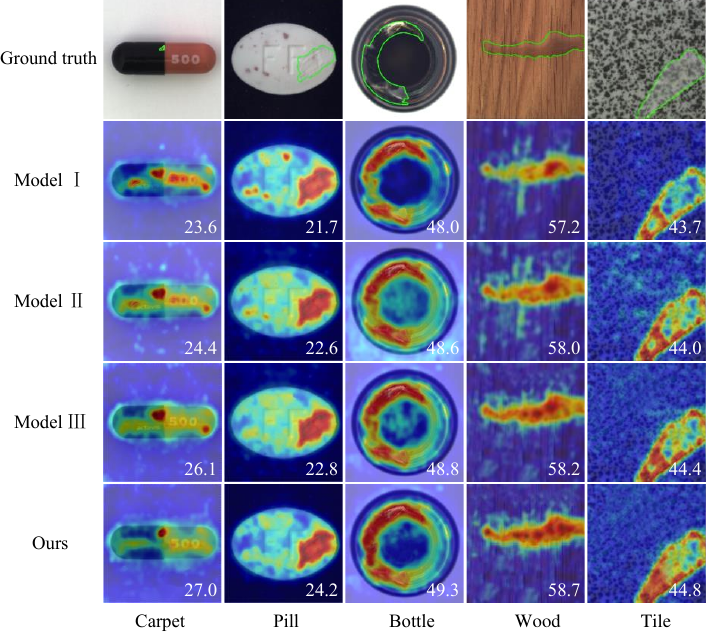}
    \caption{Qualitative comparison of progressively enabled components on representative examples from MVTec-AD. From top to bottom: Ground truth, Model I (baseline), Model II (+SRC), Model III (+SRC+DPRM), and CMRC (ours). The white number at the bottom-right of each anomaly map denotes the pixel-level IoU (\%). As more components are enabled, the anomaly maps become cleaner and more accurate, with CMRC producing the best overall localization quality.}
    \label{fig:ablation_qual_components}
\end{figure}

\begin{table}[t]
    \centering
    \caption{Complexity and efficiency comparison under a unified setting.
    All compared methods use the same CLIP ViT-L/14@336px backbone. We report
    the numbers of frozen and learnable parameters, together with the per-image
    inference time. The lower block compares different SRC implementations.
    Fast-Mamba achieves the lowest inference cost among the tested SRC variants.}
    \label{tab:freq_resgate_complexity}

    \setlength{\tabcolsep}{5.0pt}
    \renewcommand{\arraystretch}{1.08}

    \resizebox{0.82\linewidth}{!}{
    \begin{tabular}{lccc}
        \toprule
        Method
        & \makecell[c]{Frozen\\params (M)}
        & \makecell[c]{Learnable\\params (M)}
        & \makecell[c]{Inference\\time (ms)} \\
        \midrule

        AnomalyCLIP~\citep{zhou2024anomalyclip}
        & 427.9 & 5.6  & 73.9 \\

        AdaCLIP~\citep{cao2024adaclip}
        & 428.8 & 11.0 & 145.4 \\

        AdaptCLIP~\citep{gao2026adaptclip}
        & 427.9 & 1.8  & 76.9 \\

        Bayes-PFL~\citep{qu2025bayespfl}
        & 429.3 & 27.0 & 310.3 \\

        CMRC
        & 429.3 & 76.0 & 322.8 \\

        \midrule
        \multicolumn{4}{c}{SRC module ablation} \\
        \midrule

        Transformer~\citep{dosovitskiy2021vit}
        & 429.3 & 84.0 & 382.7 \\

        Mamba~\citep{gu2024mamba}
        & 429.3 & 76.0 & 350.2 \\

        Fast-Mamba (ours)
        & 429.3 & 76.0 & 322.8 \\

        \bottomrule
    \end{tabular}
    }
\end{table}
\textbf{Training convergence.}
Fig.~\ref{fig:Piexel-level} compares pixel-level AP
on MVTec-AD across training epochs.
CMRC achieves higher pixel-level AP than the
compared methods at every reported epoch and
reaches approximately 49.1\% by the final epoch.

\textbf{Complexity and efficiency.}
Table~\ref{tab:freq_resgate_complexity} reports model complexity and per-image forward time under a unified setting. We separately report the parameters of the frozen CLIP ViT-L/14@336px backbone and those of the trainable modules, including Prompt Flow/prompt learning, cross-modal alignment modules, and the additional modules introduced in CMRC, namely SRC, DPRM and SRPC. Inference time is measured on a single RTX 4090 with batch size 1, $r{=}10$ Monte-Carlo samples, and all prompt templates ensembled, {and averaged over 200 timed runs after 20 warm-up runs.} Relative to Bayes-PFL, CMRC introduces more trainable
parameters, predominantly due to SRC, while the
increase in inference time remains small under the
same evaluation protocol. We therefore view CMRC as trading moderate additional complexity for improved cross-domain evidence calibration and more reliable decision transfer from source to target domains. The lower part of Table~\ref{tab:freq_resgate_complexity} further compares sequence-modeling variants within SRC. Fast-Mamba achieves the strongest overall balance between accuracy and efficiency, so we use it by default in SRC. 

\subsection{Ablation study}
\label{sec:ablation}


\begin{table}[t]
    \centering
    \caption{Ablation on proposed component under the VisA$\rightarrow$MVTec-AD setting.
Pixel-level and image-level results are reported as AUROC (\%), AP (\%), F1max (\%), and Image-level Untuned-F1 (\%).
Higher is better for all metrics.
Best results are shown in red, and second best results are shown in blue.}
    \label{tab:ablation_components}
    \setlength{\tabcolsep}{4.5pt}
    \renewcommand{\arraystretch}{1.1}
    \resizebox{\linewidth}{!}{
    \begin{tabular}{c c c c|c c c}
        \toprule
        \makecell[c]{Model} & 
        \makecell[c]{SRC} & 
        \makecell[c]{DPRM} & 
        \makecell[c]{SRPC} & 
        \makecell[c]{Pixel-level\\(AUROC, AP, F1max)} & 
        \makecell[c]{Image-level\\(AUROC, AP, F1max)} & 
        \makecell[c]{Untuned-F1 } \\
        \midrule
        \RmNum{1}
        & \xmark & \xmark & \xmark
        & 91.2{\scriptsize$\pm 0.4$},
  46.9{\scriptsize$\pm 0.8$},
  47.8{\scriptsize$\pm 0.9$}
& 91.6{\scriptsize$\pm 0.4$},
  95.7{\scriptsize$\pm 0.6$},
  92.0{\scriptsize$\pm 0.8$}
& 84.3{\scriptsize$\pm 0.8$} \\

        \RmNum{2}
        & \cmark & \xmark & \xmark
        & 91.7{\scriptsize$\pm 0.5$}, 47.4{\scriptsize$\pm 0.9$}, 48.0{\scriptsize$\pm 1.0$}
        & 91.8{\scriptsize$\pm 0.6$}, {95.8{\scriptsize$\pm 0.4$}}, {92.1{\scriptsize$\pm 0.3$}}
        & 84.7{\scriptsize$\pm 0.6$} \\
        \RmNum{3}
        & \cmark & \cmark & \xmark
        & \textcolor{blue}{91.8{\scriptsize$\pm 0.3$}}, \textcolor{blue}{47.6{\scriptsize$\pm 0.4$}}, \textcolor{blue}{48.1{\scriptsize$\pm 0.7$}}
        & \textcolor{blue}{92.8{\scriptsize$\pm 0.5$}}, \textcolor{blue}{96.2{\scriptsize$\pm 0.3$}}, \textcolor{blue}{92.5{\scriptsize$\pm 0.3$}}
        & \textcolor{blue}{86.6{\scriptsize$\pm 0.4$}} \\
        
        Ours
        & \cmark & \cmark & \cmark
        & \textcolor{red}{92.1{\scriptsize$\pm 0.4$}}, \textcolor{red}{49.1{\scriptsize$\pm 0.7$}}, \textcolor{red}{49.4{\scriptsize$\pm 0.8$}}
        & \textcolor{red}{93.1{\scriptsize$\pm 0.4$}}, \textcolor{red}{96.9{\scriptsize$\pm 0.5$}}, \textcolor{red}{93.0{\scriptsize$\pm 0.6$}}
        & \textcolor{red}{88.1{\scriptsize$\pm 0.6$}} \\

        \bottomrule
    \end{tabular}}
\end{table}

\begin{figure}[t]
    \centering
    \includegraphics[width=0.95\columnwidth]{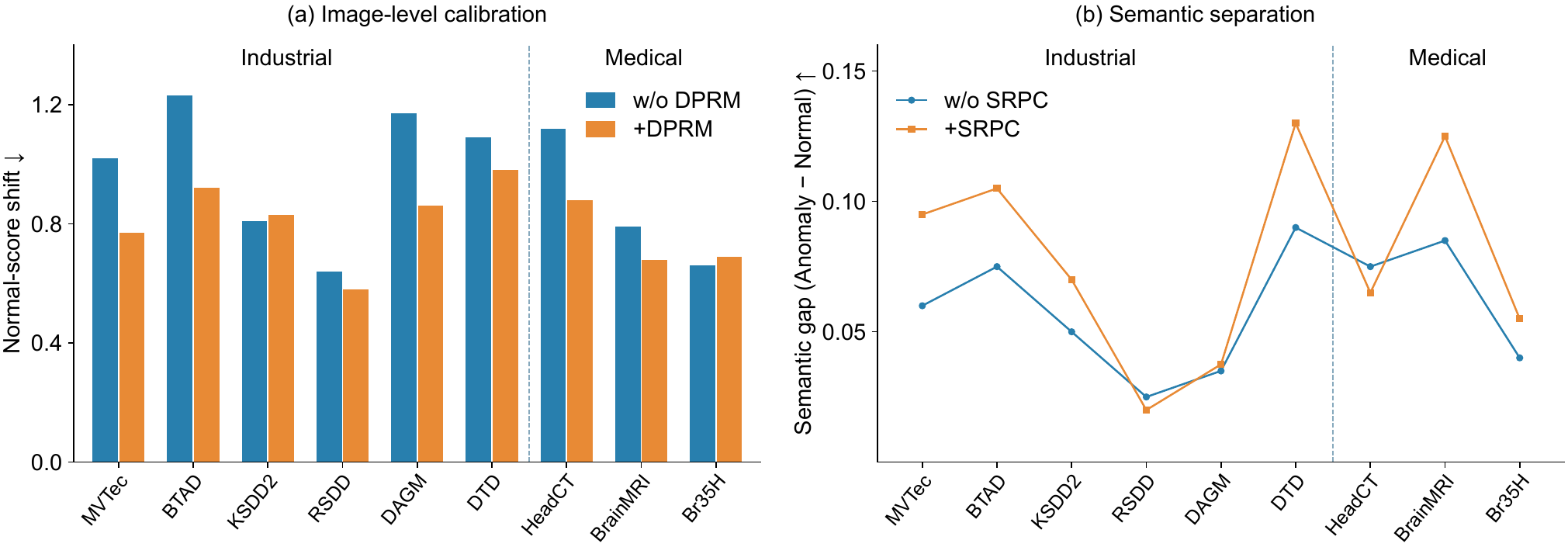}
    \caption{{
    \fang{Direct analysis of image-level score shift and semantic separation
across unseen industrial and medical target domains.}
    (a) Image-level normal-score shift before and after introducing DPRM,
measured as the difference between the mean source- and target-domain
normal scores in units of each variant's own source-domain standard
deviation. Lower is better.
    (b) \fang{Semantic separation before and after introducing SRPC}, measured as
the difference between the mean target-domain semantic anomaly scores
$s_{\mathrm{text}}$ of anomalous and normal samples (anomaly minus normal).
Higher is better.
    }}
    \label{fig:multilevel_calibration}
\end{figure}

\begin{table}[t]
    \centering
    \caption{{Ablation of fusion weights for anomaly scores. We compare single-branch baselines with several fixed fusion-weight configurations $(\omega_1,\omega_2,\omega_3)$, corresponding to $s_{\mathrm{text}}$, $s_{\mathrm{dprm}}$, and $s_{\mathrm{pix}}$, respectively. Image-level results are reported as AUROC (\%), AP (\%), F1max (\%) and Untuned-F1 (\%). Best results are shown in red, second best are shown in blue.}}
    \label{tab:ablation_fusion}
    \setlength{\tabcolsep}{4.0pt}
    \renewcommand{\arraystretch}{1.12}
    \resizebox{0.85\linewidth}{!}{
    \begin{tabular}{lcccc}
        \toprule
        \multirow{2}{*}{Configuration}
        & \multicolumn{2}{c}{MVTec-AD}
        & \multicolumn{2}{c}{Br35H} \\
        \cmidrule(lr){2-3} \cmidrule(lr){4-5}
        & \makecell[c]{Image-level\\(AUROC, AP, F1max)}
        & \makecell[c]{Untuned-F1}
        & \makecell[c]{Image-level\\(AUROC, AP, F1max)}
        & \makecell[c]{Untuned-F1} \\
        \midrule

        Text only $(1.0, 0.0, 0.0)$
        & 92.6{\scriptsize$\pm 0.4$},
          96.5{\scriptsize$\pm 0.3$},
          92.5{\scriptsize$\pm 0.6$}
        & 87.0{\scriptsize$\pm 0.9$}
        & 95.4{\scriptsize$\pm 0.2$},
          93.9{\scriptsize$\pm 0.4$},
          91.3{\scriptsize$\pm 0.6$}
        & 86.9{\scriptsize$\pm 1.0$} \\

        DPRM only $(0.0, 1.0, 0.0)$
        & 90.8{\scriptsize$\pm 0.2$},
          94.8{\scriptsize$\pm 0.5$},
          91.1{\scriptsize$\pm 0.4$}
        & 85.3{\scriptsize$\pm 1.2$}
        & 87.4{\scriptsize$\pm 0.4$},
          82.8{\scriptsize$\pm 0.5$},
          82.2{\scriptsize$\pm 0.3$}
        & 79.4{\scriptsize$\pm 1.6$} \\

        Pixel only $(0.0, 0.0, 1.0)$
        & 92.4{\scriptsize$\pm 0.5$},
          96.3{\scriptsize$\pm 0.3$},
          92.6{\scriptsize$\pm 0.6$}
        & 86.6{\scriptsize$\pm 1.0$}
        & 82.7{\scriptsize$\pm 0.8$},
          81.3{\scriptsize$\pm 0.3$},
          76.8{\scriptsize$\pm 0.9$}
        & 73.9{\scriptsize$\pm 1.4$} \\

        Text\,+\,DPRM $(0.9, 0.1, 0.0)$
        & \textcolor{blue}{92.9{\scriptsize$\pm 0.4$}},
          \textcolor{blue}{96.7{\scriptsize$\pm 0.4$}},
          \textcolor{blue}{92.8{\scriptsize$\pm 0.3$}}
        & 87.4{\scriptsize$\pm 0.7$}
        & \textcolor{blue}{95.7{\scriptsize$\pm 0.4$}},
          \textcolor{red}{94.2{\scriptsize$\pm 0.5$}},
          \textcolor{blue}{91.5{\scriptsize$\pm 0.2$}}
        & \textcolor{blue}{87.7{\scriptsize$\pm 0.8$}} \\

        Text\,+\,Pixel $(0.9, 0.0, 0.1)$
        & 92.8{\scriptsize$\pm 0.3$},
          96.6{\scriptsize$\pm 0.4$},
          \textcolor{blue}{92.8{\scriptsize$\pm 0.6$}}
        & \textcolor{blue}{87.6{\scriptsize$\pm 0.9$}}
        & 95.5{\scriptsize$\pm 0.2$},
          \textcolor{blue}{94.0{\scriptsize$\pm 0.4$}},
          91.4{\scriptsize$\pm 0.5$}
        & 87.3{\scriptsize$\pm 1.0$} \\

        Ours $(0.8, 0.1, 0.1)$
        & \textcolor{red}{93.1{\scriptsize$\pm 0.4$}},
          \textcolor{red}{96.9{\scriptsize$\pm 0.5$}},
          \textcolor{red}{93.0{\scriptsize$\pm 0.6$}}
        & \textcolor{red}{88.1{\scriptsize$\pm 0.6$}}
        & \textcolor{red}{95.9{\scriptsize$\pm 0.7$}},
          \textcolor{red}{94.2{\scriptsize$\pm 0.6$}},
          \textcolor{red}{91.8{\scriptsize$\pm 0.9$}}
        & \textcolor{red}{88.2{\scriptsize$\pm 1.1$}} \\

        \bottomrule
    \end{tabular}}
\end{table}

\begin{table}[t]
    \centering
    \caption{Effect of the two-stage training strategy.
    Comparison with a single-stage variant under the
    same maximum training budget of 20 epochs.
    The single-stage variant jointly optimizes all
    trainable components throughout training, whereas
    the two-stage variant freezes the calibration
    modules and prompts in Stage~\RmNum{2} and
    continues refining only the image-level branch.
    Image-level results are reported as AUROC (\%),
    AP (\%), and F1max (\%). Best results are shown
    in red and second-best results in blue.}
    \label{tab:training_schedule}
    \setlength{\tabcolsep}{4.0pt}
    \renewcommand{\arraystretch}{1.05}
    \small
    \resizebox{0.50\linewidth}{!}{
    \begin{tabular}{lcc}
        \toprule
        Dataset & Single-stage & Two-stage \\
        \midrule
        \multicolumn{3}{c}{{Image-level (AUROC, AP, F1max)}} \\
        \midrule
        
        MVTec-AD
        & \textcolor{blue}{90.8{\scriptsize$\pm 0.6$}}, \textcolor{blue}{96.0{\scriptsize$\pm 0.4$}}, \textcolor{blue}{92.3{\scriptsize$\pm 0.2$}}
        & \textcolor{red}{93.1{\scriptsize$\pm 0.4$}}, \textcolor{red}{96.9{\scriptsize$\pm 0.5$}}, \textcolor{red}{93.0{\scriptsize$\pm 0.6$}} \\
        
        BTAD
        & \textcolor{red}{95.6{\scriptsize$\pm 0.4$}}, \textcolor{red}{98.9{\scriptsize$\pm 0.4$}}, \textcolor{red}{95.1{\scriptsize$\pm 0.4$}}
        & \textcolor{blue}{94.9{\scriptsize$\pm 0.4$}}, \textcolor{blue}{98.4{\scriptsize$\pm 0.7$}}, \textcolor{blue}{94.9{\scriptsize$\pm 0.7$}} \\
        
        KSDD2
        & \textcolor{blue}{96.9{\scriptsize$\pm 0.2$}}, \textcolor{blue}{97.4{\scriptsize$\pm 0.4$}}, \textcolor{blue}{91.7{\scriptsize$\pm 0.3$}}
        & \textcolor{red}{98.1{\scriptsize$\pm 0.3$}}, \textcolor{red}{98.4{\scriptsize$\pm 0.5$}}, \textcolor{red}{93.0{\scriptsize$\pm 0.6$}} \\
        
        RSDD
        & \textcolor{blue}{98.2{\scriptsize$\pm 0.4$}}, \textcolor{blue}{98.2{\scriptsize$\pm 0.3$}}, \textcolor{blue}{94.1{\scriptsize$\pm 0.3$}}
        & \textcolor{red}{98.3{\scriptsize$\pm 0.4$}}, \textcolor{red}{98.4{\scriptsize$\pm 0.4$}}, \textcolor{red}{94.6{\scriptsize$\pm 0.8$}} \\
        
        DAGM
        & \textcolor{blue}{96.0{\scriptsize$\pm 0.5$}}, \textcolor{blue}{97.4{\scriptsize$\pm 0.3$}}, \textcolor{blue}{95.3{\scriptsize$\pm 0.2$}}
        & \textcolor{red}{98.1{\scriptsize$\pm 0.4$}}, \textcolor{red}{98.6{\scriptsize$\pm 0.4$}}, \textcolor{red}{97.8{\scriptsize$\pm 0.5$}} \\
        
        DTD
        & \textcolor{blue}{97.4{\scriptsize$\pm 0.3$}}, \textcolor{blue}{99.1{\scriptsize$\pm 0.4$}}, \textcolor{blue}{96.9{\scriptsize$\pm 0.3$}}
        & \textcolor{red}{98.3{\scriptsize$\pm 0.2$}}, \textcolor{red}{99.4{\scriptsize$\pm 0.3$}}, \textcolor{red}{97.6{\scriptsize$\pm 0.5$}} \\
        
        HeadCT
        & \textcolor{blue}{92.1{\scriptsize$\pm 0.3$}}, \textcolor{blue}{91.0{\scriptsize$\pm 0.6$}}, \textcolor{blue}{91.4{\scriptsize$\pm 0.4$}}
        & \textcolor{red}{93.6{\scriptsize$\pm 0.9$}}, \textcolor{red}{91.6{\scriptsize$\pm 1.0$}}, \textcolor{red}{92.5{\scriptsize$\pm 1.0$}} \\
        
        BrainMRI
        & \textcolor{blue}{91.9{\scriptsize$\pm 0.4$}}, \textcolor{blue}{90.8{\scriptsize$\pm 0.4$}}, \textcolor{blue}{90.6{\scriptsize$\pm 0.4$}}
        & \textcolor{red}{95.4{\scriptsize$\pm 0.8$}}, \textcolor{red}{92.6{\scriptsize$\pm 0.9$}}, \textcolor{red}{92.2{\scriptsize$\pm 1.0$}} \\
        
        Br35H
        & \textcolor{blue}{92.6{\scriptsize$\pm 0.2$}}, \textcolor{blue}{91.7{\scriptsize$\pm 0.3$}}, \textcolor{blue}{90.1{\scriptsize$\pm 0.6$}}
        & \textcolor{red}{95.9{\scriptsize$\pm 0.7$}}, \textcolor{red}{94.2{\scriptsize$\pm 0.6$}}, \textcolor{red}{91.8{\scriptsize$\pm 0.9$}} \\

        \bottomrule
    \end{tabular}}
\end{table}

\begin{table}[t]
    \centering
    \caption{Ablation of local evidence calibration in SRC.
We compare generic local calibrators, including spatial attention and token denoising, with frequency-based local calibrators, including FFT gate only, Transformer, Mamba, and our Fast-Mamba.
Pixel-level and image-level results are reported as AUROC (\%), AP (\%), F1max (\%), and Image-level Untuned-F1 (\%).
Higher is better for all metrics.
Best results are shown in red, and second best results are shown in blue.}
    \label{tab:src_variants}
    \setlength{\tabcolsep}{4.0pt}
    \renewcommand{\arraystretch}{1.12}
    \resizebox{\linewidth}{!}{
    \begin{tabular}{lccc}
        \toprule
        \multicolumn{1}{c}{\multirow{2}{*}{\raisebox{-2.8ex}{Configuration}}} &
        \multicolumn{2}{c}{MVTec-AD} &
        \multicolumn{1}{c}{Kvasir} \\
        \cmidrule(lr){2-3} \cmidrule(lr){4-4}
        & \makecell[c]{Pixel-level\\(AUROC, AP, F1max)}
        & \makecell[c]{Untuned-F1 }
        & \makecell[c]{Pixel-level\\(AUROC, AP, F1max)} \\
        \midrule
        Spatial attention~\citep{woo2018cbam}
        & 91.1{\scriptsize$\pm 0.3$}, 46.6{\scriptsize$\pm 0.6$}, 47.1{\scriptsize$\pm 1.0$}
        & 82.6{\scriptsize$\pm 0.3$}
        & 83.2{\scriptsize$\pm 0.7$}, 47.1{\scriptsize$\pm 0.6$}, 51.5{\scriptsize$\pm 0.4$} \\

        Token denoising~\citep{gong2019memae}
        & 90.9{\scriptsize$\pm 0.5$}, 46.4{\scriptsize$\pm 0.6$}, 47.0{\scriptsize$\pm 0.9$}
        & 82.7{\scriptsize$\pm 0.7$}
        & 82.2{\scriptsize$\pm 0.6$}, 46.5{\scriptsize$\pm 0.9$}, 50.8{\scriptsize$\pm 0.6$} \\

        FFT gate only~\citep{gong2025feclip}
        & 91.3{\scriptsize$\pm 0.5$}, 46.5{\scriptsize$\pm 0.7$}, \textcolor{blue}{47.8{\scriptsize$\pm 0.6$}}
        & 83.2{\scriptsize$\pm 0.5$}
        & 83.4{\scriptsize$\pm 0.4$}, 47.6{\scriptsize$\pm 0.8$}, 51.8{\scriptsize$\pm 1.0$} \\

        Transformer~\citep{dosovitskiy2021vit}
        & 91.4{\scriptsize$\pm 0.5$}, 46.0{\scriptsize$\pm 0.7$}, 47.2{\scriptsize$\pm 0.6$}
        & 83.4{\scriptsize$\pm 0.6$}
        & 83.1{\scriptsize$\pm 0.8$}, 47.4{\scriptsize$\pm 0.4$}, 51.5{\scriptsize$\pm 0.9$} \\

        Mamba~\citep{gu2024mamba}
        & \textcolor{blue}{91.6{\scriptsize$\pm 0.6$}, 47.1{\scriptsize$\pm 0.9$}}, 47.6{\scriptsize$\pm 1.1$}
        & \textcolor{blue}{84.0{\scriptsize$\pm 0.7$}}
        & \textcolor{blue}{83.6{\scriptsize$\pm 0.6$}, 47.9{\scriptsize$\pm 0.7$}, 52.0{\scriptsize$\pm 0.7$}} \\

        Fast-Mamba (ours)
        & \textcolor{red}{91.7{\scriptsize$\pm 0.5$}, 47.4{\scriptsize$\pm 0.9$}, 48.0{\scriptsize$\pm 1.0$}}
        & \textcolor{red}{84.7{\scriptsize$\pm 0.6$}}
        & \textcolor{red}{84.2{\scriptsize$\pm 0.3$}, 48.6{\scriptsize$\pm 0.4$}, 53.2{\scriptsize$\pm 0.5$}} \\
        \bottomrule
    \end{tabular}}
\end{table}



{\textbf{Ablation on proposed components (SRC, DPRM, and SRPC).}}
Table~\ref{tab:ablation_components} reports progressive ablations of the core calibration modules. Relative to the baseline without calibration components, enabling SRC already improves both pixel-level and image-level performance, showing that spectral stabilization is beneficial under cross-domain shift. Adding DPRM brings further gains, especially in image-level metrics and Untuned-F1, indicating that prototype-based reference construction improves score stability under transfer. Incorporating SRPC on top of SRC and DPRM yields the best overall results, confirming that semantic calibration provides complementary benefits beyond pixel-level stabilization and image-level anchoring. Overall, the results support that the three modules are complementary and that multi-level calibration is most effective when all components are used together.

Fig.~\ref{fig:ablation_qual_components} shows the same trend qualitatively. SRC suppresses fragmented responses and background noise, DPRM stabilizes image-level score calibration, and SRPC further sharpens anomaly regions while suppressing non-anomalous activations. The progressively cleaner anomaly maps are consistent with the quantitative gains in Table~\ref{tab:ablation_components}.

{Fig.~\ref{fig:multilevel_calibration} further examines
the effects of DPRM and SRPC across nine target domains.
Adding DPRM reduces normal-score shift on seven targets.
Adding SRPC increases the normal-anomaly semantic score gap on
seven targets, with exceptions on RSDD and HeadCT.
These results support prototype referencing and
improved semantic separation. \fang{The semantic gap is a diagnostic of semantic separation,
not a direct measure of threshold transfer.}
}

{\textbf{Ablation of fusion weights for anomaly scores.}}
{Table~\ref{tab:ablation_fusion} evaluates the fusion strategies for anomaly scores. While the text-matching branch is the strongest individually, integrating it with DPRM or pixel scores yields consistent AUROC gains (e.g., +0.3 with DPRM). 
Combining all three branches achieves the optimal results, proving their complementarity. We use the final fusion weights $(\omega_1,\omega_2,\omega_3)=(0.8,0.1,0.1)$ to keep the text score dominant. Note that this ablation strictly applies to image-level classification, as these weights act solely on the final score $s_{\mathrm{final}}$.}


{\textbf{Ablation of the training schedule.}
Table~\ref{tab:training_schedule} compares the
two-stage schedule with a single-stage variant under
the same maximum training budget of 20 epochs.
Unlike the single-stage variant, which jointly
optimizes all trainable components throughout
training, the two-stage schedule freezes the
calibration modules and prompts in Stage~\RmNum{2}
and refines only the image-level branch.
The two-stage schedule yields improvements on most
datasets, with the largest gains on datasets such as
BrainMRI, DAGM, and Br35H, indicating that
Stage-II refinement provides benefits beyond
joint training alone.
}

{\textbf{Ablation of local evidence calibration in SRC.}}
{
Table~\ref{tab:src_variants} studies the effects of the local calibrator and sequence model in SRC.
We first compare local calibrators without sequence modeling, including spatial attention~\citep{woo2018cbam}, token denoising~\citep{gong2019memae}, and the FFT gate~\citep{gong2025feclip}. The FFT gate performs best, showing that frequency-domain calibration is more effective than spatial-domain calibration.
We then add sequence modeling on top of the FFT gate using Transformer~\citep{dosovitskiy2021vit}, Mamba~\citep{gu2024mamba}, and Fast-Mamba.  {Compared with the FFT-gate-only baseline, Mamba and Fast-Mamba improve most metrics, whereas Transformer improves MVTec-AD AUROC and Untuned-F1 but slightly underperforms on Kvasir. This indicates that the benefit of sequence modeling depends on the chosen architecture.} Our Fast-Mamba achieves the best overall performance on both datasets, including the highest Untuned-F1 on MVTec-AD.
}

{\textbf{Ablation of prototype-bank organization in DPRM.}}
{Table~\ref{tab:dtpm_bank_organization} compares a conventional 
single-tier prototype memory with two variants of our 
prototype-bank design. \fang{A single-tier memory~\citep{huang2024protoad}
already provides a usable image-level reference, and using only
the global tier improves all metrics. Adding domain-residual banks
gives further consistent gains on both MVTec-AD and Br35H, with
additional gains in AP and Untuned-F1. These gains suggest that
the per-class residual banks provide useful additional capacity
in the source-trained prototype memory.}}


\begin{table}[t]
    \centering
    \caption{Ablation of prototype-bank organization in DPRM. Single-tier memory~\citep{huang2024protoad}
uses a shared prototype bank with direct matching;
global-tier-only retains DPRM's sparse reconstruction
and scoring but removes the domain-residual banks;
 full DPRM combines both tiers during source-domain fitting and uses only the global bank as reference for unseen target classes. Image-level results are reported as AUROC (\%), AP (\%), F1max (\%), and Image-level Untuned-F1 (\%); higher is better. Best results are shown in red, second best in blue.}
    \label{tab:dtpm_bank_organization}
    \setlength{\tabcolsep}{4.0pt}
    \renewcommand{\arraystretch}{1.12}
    \resizebox{0.8\linewidth}{!}{
    \begin{tabular}{lcccc}
        \toprule
        \multicolumn{1}{c}{\multirow{2}{*}{\raisebox{-2.8ex}{Configuration}}} &
        \multicolumn{2}{c}{MVTec-AD} &
        \multicolumn{2}{c}{Br35H} \\
        \cmidrule(lr){2-3} \cmidrule(lr){4-5}
        & \makecell[c]{Image-level\\(AUROC, AP, F1max)}
        & \makecell[c]{Untuned-F1}
        & \makecell[c]{Image-level\\(AUROC, AP, F1max)}
        & \makecell[c]{Untuned-F1} \\
        \midrule

        Single-tier memory
        & 92.2{\scriptsize$\pm 0.4$}, 95.3{\scriptsize$\pm 0.4$}, 92.4{\scriptsize$\pm 0.4$}
        & 87.6{\scriptsize$\pm 0.6$}
        & 95.3{\scriptsize$\pm 0.2$}, 93.4{\scriptsize$\pm 0.3$}, 91.2{\scriptsize$\pm 0.3$}
        & 87.8{\scriptsize$\pm 0.3$} \\

        Global tier only
        & \textcolor{blue}{92.7{\scriptsize$\pm 0.5$}, 95.8{\scriptsize$\pm 0.3$}, 92.6{\scriptsize$\pm 0.4$}}
        & \textcolor{blue}{87.8{\scriptsize$\pm 0.3$}}
        & \textcolor{blue}{95.6{\scriptsize$\pm 0.4$}, 93.7{\scriptsize$\pm 0.6$}, 91.5{\scriptsize$\pm 0.6$}}
        & \textcolor{blue}{87.9{\scriptsize$\pm 0.8$}} \\

        DPRM (ours)
        & \textcolor{red}{93.1{\scriptsize$\pm 0.4$}, 96.9{\scriptsize$\pm 0.5$}, 93.0{\scriptsize$\pm 0.6$}}
        & \textcolor{red}{88.1{\scriptsize$\pm 0.6$}}
        & \textcolor{red}{95.9{\scriptsize$\pm 0.7$}, 94.2{\scriptsize$\pm 0.6$}, 91.8{\scriptsize$\pm 0.9$}}
        & \textcolor{red}{88.2{\scriptsize$\pm 1.1$}} \\

        \bottomrule
    \end{tabular}}
\end{table}
\begin{table}[t]
    \centering
    \caption{Ablation of semantic calibration strategy in
SRPC.
We compare {logit temperature scaling}~\citep{guo2017calibration} baselines with prompt-token calibration designs.
Pixel-level and image-level results are reported as AUROC (\%), AP (\%), F1max (\%), and Image-level Untuned-F1 (\%).
Higher is better for all metrics.
Best results are shown in red, and second best results are shown in blue.}
    \label{tab:srpc_calibration}
    \renewcommand{\arraystretch}{1.12}
    \resizebox{\linewidth}{!}{
    \begin{tabular}{lcccc}
        \toprule
        \multicolumn{1}{c}{\multirow{2}{*}{\raisebox{-2.8ex}{Configuration}}} &
        \multicolumn{2}{c}{MVTec-AD} &
        \multicolumn{2}{c}{Br35H} \\
        \cmidrule(lr){2-3} \cmidrule(lr){4-5}
        & \makecell[c]{Pixel-level\\(AUROC, AP, F1max)}
        & \makecell[c]{Untuned-F1 }
        & \makecell[c]{Image-level\\(AUROC, AP, F1max)}
        & \makecell[c]{Untuned-F1 } \\
        \midrule
        Global logit temp.~\citep{guo2017calibration}
        & 91.3{\scriptsize$\pm 0.6$}, 47.4{\scriptsize$\pm 0.8$}, 47.8{\scriptsize$\pm 0.8$}
        & 84.0{\scriptsize$\pm 0.6$}
        & 92.8{\scriptsize$\pm 0.5$}, 92.4{\scriptsize$\pm 0.3$}, 90.9{\scriptsize$\pm 0.4$}
        & 72.1{\scriptsize$\pm 0.9$} \\

        Class-wise logit temp.~\citep{guo2017calibration}
        & 91.2{\scriptsize$\pm 0.6$}, 47.6{\scriptsize$\pm 0.7$}, 48.0{\scriptsize$\pm 0.4$}
        & \textcolor{blue}{85.4{\scriptsize$\pm 0.3$}}
        & 93.1{\scriptsize$\pm 0.4$}, 92.7{\scriptsize$\pm 0.6$}, 91.2{\scriptsize$\pm 0.3$}
        & 71.8{\scriptsize$\pm 0.9$} \\

        Prompt offset
        & \textcolor{blue}{91.8{\scriptsize$\pm 0.4$}, 48.4{\scriptsize$\pm 0.4$}, 48.6{\scriptsize$\pm 0.8$}}
        & 84.0{\scriptsize$\pm 0.3$}
        & \textcolor{blue}{95.2{\scriptsize$\pm 0.3$}, 93.1{\scriptsize$\pm 0.6$}, 91.7{\scriptsize$\pm 0.4$}}
        & \textcolor{blue}{84.1{\scriptsize$\pm 0.5$}} \\

        Retrieval offset (ours)
        & \textcolor{red}{92.1{\scriptsize$\pm 0.4$}, 49.1{\scriptsize$\pm 0.7$}, 49.4{\scriptsize$\pm 0.8$}}
        & \textcolor{red}{88.1{\scriptsize$\pm 0.6$}}
        & \textcolor{red}{95.9{\scriptsize$\pm 0.7$}, 94.2{\scriptsize$\pm 0.6$}, 91.8{\scriptsize$\pm 0.9$}}
        & \textcolor{red}{88.2{\scriptsize$\pm 1.1$}} \\

        \bottomrule
    \end{tabular}}
\end{table}

{\textbf{Ablation of semantic calibration strategy in SRPC.}}
{Table~\ref{tab:srpc_calibration} compares post-hoc temperature scaling baselines~\citep{guo2017calibration} with prompt-token calibration designs in SRPC.
{Logit temperature scaling~\citep{guo2017calibration}} yields only limited improvements,
 suggesting that simply rescaling logits is insufficient to correct semantic inconsistency across categories. 
In contrast, calibrating prompt tokens before text encoding leads to clear gains on both MVTec-AD and Br35H, and adding {retrieval-based offset calibration}~\citep{zhang2022tipadapter} further improves all metrics, especially Untuned-F1. 
For unseen categories, the prompt-offset baseline
uses the shared offset without semantic retrieval. These results indicate that SRPC is more effective when semantic calibration is performed at the prompt-representation level rather than only at the score level.} 




\section{Conclusion}
\label{sec:conclusion}
In this paper, we have presented CMRC, a multi-level calibration framework that reframes cross-domain ZSAD as a representation calibration problem rather than a prompt engineering challenge. Through three coordinated mechanisms, SRC, DPRM, and SRPC, CMRC jointly stabilizes pixel-level, image-level, and semantic-level decision signals under domain shift. We conduct extensive experiments across 15 real-world benchmarks spanning industrial inspection and clinical medical imaging, covering surface defects, brain tumors, skin lesions, and gastrointestinal polyps. {Beyond threshold-free metrics such as AUROC and AP, our analysis on the
Untuned-F1 metric demonstrates that CMRC improves detection performance
when source-selected thresholds are directly applied to unseen target domains,
a property of direct practical importance in deployment settings where target-domain
recalibration is {unavailable or impractical}.} These findings suggest that \fang{jointly stabilizing multi-level representations and decision scores} is {a useful direction} for building anomaly detectors that can be deployed across domains without {target-domain threshold recalibration}. 

\textbf{Limitations and future directions.} 
Our approach comes with certain limitations. First, CMRC still depends on the quality of the underlying CLIP visual representations, which may limit robustness in domains with severe appearance gaps from the VLM's pre-training distribution, such as specialized medical modalities. Second, the dual-tier prototype memory currently relies on fixed update rules; more adaptive capacity allocation and update strategies would better cover long-tail and fine-grained anomaly categories. Third, while SRPC leverages nearest-neighbor retrieval for unseen class calibration, its effectiveness may degrade when source and target categories are semantically distant. A more expressive retrieval mechanism and broader source class coverage would be promising directions for future work.

\section*{Acknowledgements}

The authors sincerely thank the anonymous
reviewers for their constructive comments.
H. Fang was supported by the Master's Innovation
Foundation of Wenzhou University (Grant No. 3162025004110).

\section*{CRediT authorship contribution statement}

\textbf{Hangxu Fang:} Conceptualization, Methodology, Software,  
Writing -- original draft. 
\textbf{Gui Wang:} Methodology, Validation, Formal analysis, 
Writing -- review \& editing. 
\textbf{Jinjian Wu:} Validation, Formal analysis, 
Writing -- review \& editing. 
\textbf{Liyan An:} Validation, Data curation, 
Writing -- original draft. 
\textbf{Wanglong Lu:} Conceptualization, Methodology, Supervision,
Writing -- review \& editing. 
\textbf{Hanli Zhao:} Conceptualization, Methodology, Supervision, Project administration,
Writing -- review \& editing.
\section*{Declaration of generative AI and AI-assisted
technologies in the manuscript preparation process}

During the preparation of this work, the authors used
ChatGPT (OpenAI) to assist with language polishing,
text organization, and improving readability.
After using this tool, the authors reviewed and
edited the content as needed and take full
responsibility for the content of the published article.
\bibliographystyle{elsarticle-harv}
\bibliography{references}     

\end{document}